\let\IMMDlabel\label
\let\IMMDrefstepcounter\refstepcounter
\AddToHook{package/hyperref/before}{%
  \let\label\IMMDlabel
  \let\refstepcounter\IMMDrefstepcounter
}

\documentclass[onefignum,onetabnum]{siamart171218}

\usepackage{lipsum}
\usepackage{amsfonts}
\usepackage{graphicx}
\usepackage{epstopdf}
\usepackage{algorithmic}
\ifpdf
  \DeclareGraphicsExtensions{.eps,.pdf,.png,.jpg}
\else
  \DeclareGraphicsExtensions{.eps}
\fi

\newsiamremark{remark}{Remark}
\newsiamremark{hypothesis}{Hypothesis}
\crefname{hypothesis}{Hypothesis}{Hypotheses}
\newsiamthm{claim}{Claim}

\headers{Unpaired Denoising via Multi-Mask Distillation}
{Chenglong Bao, Zuowei Shen, Hui Zhang, and Yihang Zou}

\title{Unpaired Image Denoising via Iterative Multi-Mask Distillation}

\author{Chenglong Bao\thanks{Yau Mathematical Sciences Center, Tsinghua University, Beijing, China, Beijing Institute of Mathematical Sciences and Applications, Beijing, China, and State Key Laboratory of Membrane Sciences, Tsinghua University, Beijing, China (\email{clbao@tsinghua.edu.cn}).}
\and 
Zuowei Shen\thanks{Department of Mathematics, National University of Singapore, Singapore (\email{matzuows@nus.edu.sg}).}
\and
Hui Zhang\thanks{Qiuzhen College, Tsinghua University, Beijing, China (\email{zhanghui23@mails.tsinghua.edu.cn}).}
\and 
Yihang Zou\thanks{Yau Mathematical Sciences Center and Department of Mathematical Sciences, Tsinghua University, Beijing, China (\email{zou-yh21@mails.tsinghua.edu.cn}).}
}

\usepackage{amsopn}

\makeatletter
\newcommand*{\addFileDependency}[1]{
  \typeout{(#1)}
  \@addtofilelist{#1}
  \IfFileExists{#1}{}{\typeout{No file #1.}}
}
\makeatother

\ifpdf
\hypersetup{
  pdftitle={Unpaired Image Denoising via Iterative Multi-Mask Distillation},
  pdfauthor={Chenglong Bao, Zuowei Shen, Hui Zhang, and Yihang Zou}
}
\fi

\usepackage{amsmath,amsfonts,bm}
\usepackage{amssymb}

\newcommand{\df}[1]{\mathrm{d}#1}

\def\rva{{\mathbf{a}}}

\def\rvh{{\mathbf{h}}}
\def\rvu{{\mathbf{i}}}

\def\rvm{{\mathbf{m}}}
\def\rvn{{\mathbf{n}}}

\def\rvu{{\mathbf{u}}}
\def\rvv{{\mathbf{v}}}

\def\rvx{{\mathbf{x}}}
\def\rvy{{\mathbf{y}}}
\def\rvz{{\mathbf{z}}}

\def\va{{\bm{a}}}

\def\vg{{\bm{g}}}

\def\vu{{\bm{u}}}

\def\vw{{\bm{w}}}
\def\vx{{\bm{x}}}
\def\vy{{\bm{y}}}

\def\mA{{\bm{A}}}

\def\mD{{\bm{D}}}

\def\mI{{\bm{I}}}
\def\mJ{{\bm{J}}}

\def\mU{{\bm{U}}}

\def\mW{{\bm{W}}}

\DeclareMathAlphabet{\mathsfit}{\encodingdefault}{\sfdefault}{m}{sl}
\SetMathAlphabet{\mathsfit}{bold}{\encodingdefault}{\sfdefault}{bx}{n}

\def\gE{{\mathcal{E}}}
\def\gF{{\mathcal{F}}}

\def\gR{{\mathcal{R}}}

\def\gW{{\mathcal{W}}}

\def\sI{{\mathbb{I}}}

\def\sR{{\mathbb{R}}}

\newcommand{\E}{\mathbb{E}}

\newcommand{\Cov}{\mathrm{Cov}}

\newcommand{\Tr}{\mathrm{Tr}}

\DeclareMathOperator*{\argmin}{arg\,min}

\usepackage{booktabs,multirow}
\newtheorem{assumption}{Assumption}
\usepackage{algorithmic}

\AddToHook{env/proposition/begin}{\crefalias{theorem}{proposition}}
\AddToHook{env/lemma/begin}{\crefalias{theorem}{lemma}}
\AddToHook{env/remark/begin}{\crefalias{theorem}{remark}}
\AtBeginDocument{%
  \AddToHook{cmd/appendix/after}{%
    \crefalias{section}{appendix}%
    \crefalias{subsection}{subappendix}%
  }%
}

\begin{document}
\maketitle
\begin{abstract}
Unpaired image denoising alleviates the practical challenge of acquiring accurately aligned clean--noisy image pairs, but the correspondence between clean and noisy images remains unidentifiable. Building on a probabilistic graphical model, we construct realistic pseudo-pairs in both the clean and noisy domains to enable efficient denoiser training. We further introduce a multi-mask strategy to mitigate the effects of imperfect synthetic samples on denoiser training and provide a theoretical analysis supporting its effectiveness. In addition, we develop an iterative self-distillation strategy to improve denoising performance and inference efficiency. The resulting framework, termed \emph{Learn from Unpaired Data with Iterative Multi-Mask Distillation} (LUD-IMMD), outperforms existing self-supervised and unpaired denoising methods on real-world benchmarks and challenging cryo-electron microscopy (cryo-EM) denoising tasks.
\end{abstract}


\section{Introduction}

Image denoising aims to recover the underlying clean image $\rvx$ from a noisy observation $\rvy$ under the observation model $\rvy = \rvx + \rvn$, where $\rvn$ denotes the noise component. Although supervised denoising methods have achieved remarkable performance~\cite{zhang2017dncnn,chen2022nafnet,zamir2022restormer}, their training requires large amounts of high-quality paired samples $(\rvx, \rvy) \sim q_{X,Y}$. Acquiring such data is often costly and sometimes infeasible in real-world settings, which creates a substantial data bottleneck.

To reduce reliance on paired training data, self-supervised methods train denoisers using only noisy observations by exploiting signal redundancy and accounting for spatial correlations in real-world noise~\cite{krull2019noise2void,batson2019noise2self,lee2022apbsn,li2023sdap,jang2023puca,wang2023lgbpn,li2023spatially,chen2023atbsn}. Zero-shot methods either train an image-specific denoiser from scratch using the internal statistics of a single test image or network inductive biases~\cite{zheng2021unsupervised,ulyanov2018deep,quan2020self2self,quan2025implicit,guo2025crossscale}, or adapt a pretrained network at test time~\cite{mansour2025tttmim,fahim2023sstta,kim2024lan,ma2024mpi,herbreteau2025noise2vst}. However, without explicit, reliable priors for the target domain, these methods may struggle to remove noise while preserving fine image details.

The unpaired setting instead uses independently sampled clean images $\rvx \sim q_X$ and noisy images $\rvy \sim q_Y$. Common unpaired denoising methods follow a two-stage procedure, which first learns a noise model $p(\cdot \mid \rvx)$ to synthesize noisy counterparts of clean images, and then trains a denoiser on the resulting pseudo-pairs~\cite{jang2021c2n,wolf2021deflow,zheng2023learn,zou2026ludmsr}. However, inevitable bias in the learned noise model yields imperfect pseudo-pairs, and real noisy observations remain underutilized during denoiser training. These limitations highlight the need for \emph{effective pseudo-pair construction in both the clean and noisy domains} and \emph{strategies to correct for imperfect synthetic samples} to reduce generalization error in unpaired image denoising.

In this paper, we propose to construct pseudo-pairs from both unpaired clean images and real noisy images building on our previous generative modeling framework LUD-MSR~\cite{zou2026ludmsr}. Specifically, we synthesize a realistic noisy counterpart for each clean image $\rvx \sim q_{X}$, and generate an auxiliary noisy observation for each real noisy image $\rvy \sim q_{Y}$. For the latter, the generated noise is designed to be conditionally independent of the original noise given the underlying clean image, thereby enabling Noise2Noise supervision~\cite{lehtinen2018noise2noise}.
We further introduce a multi-mask strategy to mitigate the training-gradient bias induced by imperfect pseudo-pairs, and theoretically analyze its effectiveness.
In addition, we develop an iterative self-distillation strategy to improve both denoising performance and inference efficiency. The resulting approach, termed \emph{Learn from Unpaired Data with Iterative Multi-Mask Distillation} (LUD-IMMD), demonstrates superior performance on real-world denoising benchmarks and cryo-electron microscopy (cryo-EM) denoising tasks. Ablation studies further validate the effectiveness of the proposed components.

The remainder of this paper is organized as follows. In~\cref{sec:method}, we describe the construction of pseudo-pairs in both the clean and noisy domains, introduce the multi-mask strategy, and present the training algorithm of LUD-IMMD. 
We then report the experimental results in~\cref{sec:experiments} and provide a theoretical analysis of the proposed method in~\cref{sec:analysis}.
Finally, we conclude the paper in~\cref{sec:conclude}.

\textbf{Notation.}
Throughout this paper, we use bold upright lowercase letters (e.g., $\rva$) to denote random variables and bold italic lowercase letters (e.g., $\va$) to denote vectors, with $a_i$ denoting the $i$-th component. Matrices are denoted by bold uppercase letters (e.g., $\mA$), with $A_{ij}$ representing the entry in the $i$-th row and $j$-th column. Images are represented as vectors in $\sR^{n}$.

\section{Methodology}
\label{sec:method}

\subsection{Preliminaries}

\begin{figure}
\centering
\includegraphics[width=0.8\linewidth]{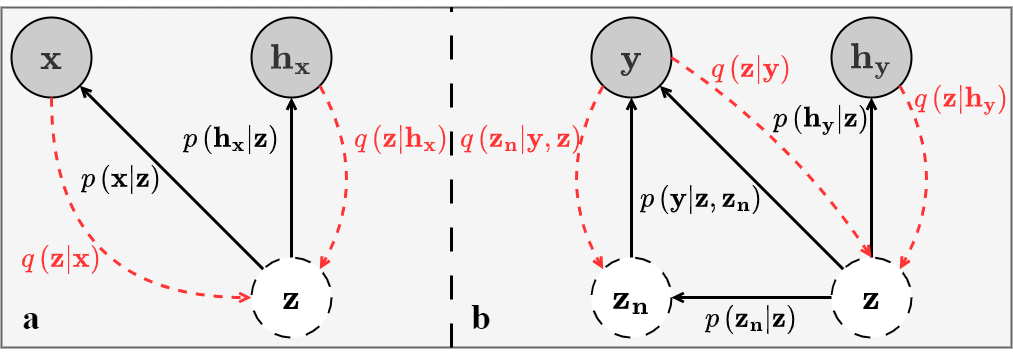}
\caption{Probabilistic graphical model underlying LUD-MSR~\cite{zou2026ludmsr}.}
\label{fig:lud-msr}
\end{figure}

We briefly review LUD-MSR~\cite{zou2026ludmsr}, our previous framework for joint distribution modeling from unpaired data. As illustrated in~\cref{fig:lud-msr}, LUD-MSR constructs auxiliary representations $\rvh_{\rvx}=h(\rvx)$ and $\rvh_{\rvy}=h(\rvy)$ for unpaired samples $\rvx\sim q_X$ and $\rvy\sim q_Y$, where
\begin{equation}
\label{eq:msr_mapping}
h:\sR^{n}\to\sR^{n};
\qquad
\vx\mapsto
\mW^{\top}\gF^{-1}\big([\gF(\mW\vx)]_{1:d},\mathbf{0}_{N-d}\big),
\end{equation}
denotes a multi-scale image representation (MSR) mapping~\cite{bao2026enhancing}. Here, $\mW\in\sR^{N\times n}$ is the analysis operator of a wavelet tight frame, $\gF:\sR^{N}\to\sR^{N}$ is an invertible mapping, $\mathbf{0}_{N-d}\in\sR^{N-d}$ denotes the zero vector, and $[\gF(\mW\vx)]_{1:d}$ denotes the first $d$ components of $\gF(\mW\vx)$, corresponding to its low-frequency component. The auxiliary representations are designed to satisfy
\begin{equation}
\label{eq:msr_condition}
\rvh_{\rvx}\approx\rvh_{\rvy}
\quad \text{for }(\rvx,\rvy)\sim q_{X,Y};
\qquad
\rvh_{\rvx}\approx\rvx
\quad \text{for }\rvx\sim q_X.
\end{equation}
The latent variables $\rvz$ and $\rvz_{\rvn}$ in~\cref{fig:lud-msr} are assumed to capture information shared across the two domains and variations specific to the $\rvy$-domain, respectively. Specifically, the model assumes that $\rvx$, $\rvh_{\rvx}$, and $\rvh_{\rvy}$ are generated from $\rvz$, whereas $\rvy$ is generated jointly from $\rvz$ and $\rvz_{\rvn}$.

When treating $\rvx$ and $\rvy$ as clean and noisy images, respectively, LUD-MSR defines the following clean-to-noisy (c2n) generation process:
\begin{equation}
\label{eq:c2n_pipeline}
p_{\mathrm{c2n}}(\hat{\rvy} \mid \rvx) = \E_{q(\rvz \mid \rvx) p(\rvz_{\rvn} \mid \rvz)} p(\hat{\rvy} \mid \rvz, \rvz_{\rvn}),
\end{equation}
which induces the following pseudo-pair distribution in the clean domain:
\begin{equation}
\label{eq:clean_domain_pair}
p_{\mathrm{c}}(\rvx, \hat{\rvy}) = q_{X}(\rvx) p_{\mathrm{c2n}}(\hat{\rvy} \mid \rvx).
\end{equation}
LUD-MSR then trains the denoiser on these pseudo-pairs by minimizing a regression loss. However, the distributional discrepancy between the learned noise generation process $p_{\mathrm{c2n}}(\cdot \mid \rvx)$ and the real noise process $q_{Y \mid X}(\cdot \mid \rvx)$ may limit the generalization ability of the resulting denoiser. Moreover, this approach does not fully exploit the available real noisy observations $\rvy \sim q_{Y}$. These limitations motivate the present work. Specifically, we construct pseudo-supervision for real noisy images, enabling them to directly contribute to denoiser training. We further introduce a multi-mask correction strategy to mitigate the training gradient bias arising from imperfect pseudo-pairs, as detailed below.

\subsection{Construction of Noisy-Domain Pseudo-Pairs}
\label{sec:n2n_construct}

In this part, we construct pseudo-supervision for each real noisy image $\rvy \sim q_{Y}$ based on the probabilistic graphical model in~\cref{fig:lud-msr}. While the auxiliary representation $\rvh_{\rvy}$ can serve as a simple pseudo-clean proxy for $\rvy$ according to~\eqref{eq:msr_condition}, it may exhibit blurring and aliasing artifacts since the MSR mapping~\eqref{eq:msr_mapping} primarily preserves coarse-scale features, thus providing insufficient guidance for high-frequency restoration. Instead, we generate an auxiliary noisy observation through the following noisy-to-noisy (n2n) process:
\begin{equation}
\label{eq:n2n_pipeline}
p_{\mathrm{n2n}}(\rvy_{\mathrm{g}} \mid \rvy)
:= p_{\mathrm{c2n}}(\rvy_{\mathrm{g}} \mid \rvh_{\rvy}) 
= \E_{q(\rvz \mid \rvh_{\rvy})p(\rvz_{\rvn} \mid \rvz)}p(\rvy_{\mathrm{g}} \mid \rvz, \rvz_{\rvn}).
\end{equation}
This process induces the following distribution of noisy-domain pseudo-pairs:
\begin{equation}
\label{eq:noisy_domain_pair0}
p_{\mathrm{n}}(\rvy_{\mathrm{g}}, \rvy) = q_{Y}(\rvy) p_{\mathrm{n2n}}(\rvy_{\mathrm{g}} \mid \rvy).
\end{equation}
Assuming that $\rvh_{\rvy}$ preserves the underlying image structure while sufficiently suppressing the noise in $\rvy$, the synthesized noise in $\rvy_{\mathrm{g}}$ is expected to be conditionally independent of the original noise in $\rvy$ given the underlying latent clean image, thereby enabling Noise2Noise supervision for $\rvy \sim  q_{Y}$. However, this conditional independence may hold only approximately in practice, resulting in residual modeling bias that we further address below.

\subsection{Multi-Mask Strategy}
\label{subsec:multi_masking}

Given the pseudo-paired data constructed in~\eqref{eq:clean_domain_pair} and~\eqref{eq:noisy_domain_pair0}, the denoiser $f_{\theta}$ can be trained by minimizing a regression loss. However, imperfections in these pseudo-pairs may introduce bias into the training gradients. Such bias may arise from \emph{modeling errors in the clean-domain noise generation process} or from \emph{violations of the conditional independence between the noise components in the noisy domain}. Motivated by the effectiveness of random masking in reducing both spatial noise correlations~\cite{lee2022apbsn} and distributional discrepancies between real and synthetic noisy images~\cite{chihaoui2025unsupervised}, we introduce a multi-mask strategy that applies random masks to noisy inputs during training.

Specifically, let $\rho_{r}$ denote the distribution of masks with mask ratio $r \in [0,1]$, where the entries of $\rvm \sim \rho_{r}$ are independently drawn from $\mathrm{Bernoulli}(1-r)$. For each clean image $\rvx \sim q_{X}$, we sample a synthetic noisy image $\hat{\rvy} \sim p_{\mathrm{c2n}}(\cdot \mid \rvx)$ and apply a random mask $\rvm \sim \rho_{r}$ to obtain $\hat{\rvy}^{(r)} = \rvm \odot \hat{\rvy}$, where $\odot$ denotes the Hadamard product. We denote the resulting conditional distribution of $\hat{\rvy}^{(r)}$ by $p^{(r)}_{\mathrm{c2n}}(\cdot \mid \rvx)$, and define the corresponding masked clean-domain pseudo-pair distribution as
\begin{equation}
\label{eq:masked_clean_joint_dist}
p_{\mathrm{c}}^{(r)}(\rvx, \hat{\rvy}^{(r)}) 
={} q_{X}(\rvx) p^{(r)}_{\mathrm{c2n}}(\hat{\rvy}^{(r)} \mid \rvx).
\end{equation}
Similarly, for each real noisy image $\rvy \sim q_{Y}$, we first sample its n2n supervision $\rvy_{\mathrm{g}} \sim p_{\mathrm{n2n}}(\cdot \mid \rvy)$, and then apply a random mask $\rvm \sim \rho_{r}$ to the original noisy observation, yielding $\rvy^{(r)} = \rvm \odot \rvy$. This induces the following masked noisy-domain pseudo-pair distribution:
\begin{equation}
\label{eq:masked_noisy_joint_dist}
p_{\mathrm{n}}^{(r)}(\rvy_{\mathrm{g}}, \rvy^{(r)})
={} \E_{q_{Y}(\rvy) \rho_{r}(\rvm)} p_{\mathrm{n2n}}(\rvy_{\mathrm{g}} \mid \rvy) \cdot \delta \big(\rvy^{(r)} - \rvm \odot \rvy \big),
\end{equation}
where $\delta(\cdot)$ denotes the Dirac delta function.
The analysis in~\cref{sec:analysis} demonstrates the effectiveness of the proposed multi-mask strategy in mitigating the training-gradient bias induced by imperfect pseudo-pairs, while revealing an inherent trade-off in the choice of mask ratio $r$ between preserving input information and improving gradient alignment in the masked domain. To balance these competing effects and exploit the complementary benefits of different mask ratios, we sample $r$ uniformly from $[0,r_{\max}]$ rather than fixing it throughout training. This yields the following training objective:
\begin{equation}
\label{eq:masked_loss}
\begin{aligned}
L_{\mathrm{tch}}(\theta) 
={} \E_{\mathrm{Unif}(r \mid 0, r_{\max})} \big[ & \E_{p_{\mathrm{c}}^{(r)}(\rvx, \hat{\rvy}^{(r)})}\|f_{\theta}(\hat{\rvy}^{(r)}) - \rvx\|_{2}^{2} \\
& + \lambda \; \E_{p_{\mathrm{n}}^{(r)}(\rvy_{\mathrm{g}}, \rvy^{(r)})} \|f_{\theta}(\rvy^{(r)}) - \rvy_{\mathrm{g}}\|_{2}^{2}\big],
\end{aligned}
\end{equation}
where $\lambda>0$ is a hyperparameter.

\subsection{Iterative Multi-Mask Distillation}
\label{subsec:immd_algorithm}

Despite the effectiveness of random masking in mitigating training-gradient bias, inference with the resulting denoiser requires Monte Carlo averaging to approximate $\E_{\mathrm{Unif}(r\mid 0,r_{\mathrm{max}})\rho_r(\rvm)} f_{\theta}(\rvm\odot\rvy)$, which entails multiple network evaluations~\cite{lee2022apbsn,chihaoui2025unsupervised}. To eliminate this computational overhead, we distill the denoiser trained with~\eqref{eq:masked_loss} into a student network that directly processes the full noisy image. We refer to this procedure as \emph{Multi-Mask Distillation} (MMD). Specifically, let $\theta^*\in\argmin_{\theta}L_{\mathrm{tch}}(\theta)$ denote the parameters of the teacher denoiser obtained by optimizing~\eqref{eq:masked_loss}. We then train a student denoiser $f_{\phi}$ using clean-domain pseudo-pairs $(\rvx,\hat{\rvy})\sim p_{\mathrm{c}}$ together with teacher-generated supervision $f_{\theta^*}(\rvm\odot\rvy)$ for real noisy images $\rvy\sim q_Y$, where $r\sim\mathrm{Unif}(\cdot\mid 0,r_{\mathrm{max}})$ and $\rvm\sim\rho_r$ are randomly sampled. The student objective is
\begin{equation}
\label{eq:distillation_loss}
\begin{aligned}
L_{\mathrm{stu}}(\phi) 
={} & \E_{p_{\mathrm{c}}(\rvx, \hat{\rvy})} \|f_{\phi}(\hat{\rvy}) - \rvx\|_{1} \\
& + \E_{\mathrm{Unif}(r \mid 0, r_{\mathrm{max}}) \rho_{r}(\rvm) q_{Y}(\rvy)} \|f_{\phi}(\rvy) - \mathrm{sg}\big(f_{\theta^*}(\rvm \odot \rvy) \big)\|_{1},
\end{aligned}
\end{equation}
where $\mathrm{sg}(\cdot)$ denotes the stop-gradient operator. By learning to reproduce teacher predictions across different mask realizations, the student denoiser learns to consolidate multi-mask supervision into a single forward pass on the full noisy image. The pseudo-code for MMD is provided in~\cref{alg:mmd}.

\begin{algorithm}[tb]
\caption{Multi-Mask Distillation (MMD)}
\label{alg:mmd}
\begin{algorithmic}[1]
\REQUIRE Clean-domain pseudo-pair distribution $p_{\mathrm{c}}(\rvx,\hat{\rvy}) = q_X(\rvx)p_{\mathrm{c2n}}(\hat{\rvy}\mid\rvx)$; noisy-domain pseudo-pair distribution $p_{\mathrm{n}}(\hat{\rvx}, \rvy) = q_{Y}(\rvy) p_{\mathrm{n}}(\hat{\rvx} \mid \rvy)$; maximum mask ratio $r_{\mathrm{max}}$; initial denoiser parameters $\theta_{\mathrm{init}}$
\ENSURE Optimized student denoiser parameters $\phi$
\STATE Initialize the teacher denoiser $f_{\theta}$ with $\theta\gets\theta_{\mathrm{init}}$
\STATE Define the masked pseudo-pair distributions as
\begin{align*}
p_{\mathrm{c}}^{(r)}(\rvx, \hat{\rvy}^{(r)}) \gets{} & q_{X}(\rvx) \cdot \E_{p_{\mathrm{c2n}}(\hat{\rvy} \mid \rvx) \rho_{r}(\rvm)} \delta(\hat{\rvy}^{(r)} - \rvm \odot \hat{\rvy}) \\
p_{\mathrm{n}}^{(r)}(\hat{\rvx}, \rvy^{(r)}) \gets{} & \E_{q_{Y}(\rvy) \rho_{r}(\rvm)} [p_{\mathrm{n}}(\hat{\rvx} \mid \rvy) \cdot \delta(\rvy^{(r)} - \rvm \odot \rvy)]
\end{align*}
\WHILE{$f_{\theta}$ has not converged}
\STATE Update $\theta$ by descending along $\nabla_{\theta}L_{\mathrm{tch}}(\theta)$ defined in~\eqref{eq:masked_loss}
\ENDWHILE
\STATE Initialize the student denoiser $f_{\phi}$ with $\phi\gets\theta$
\WHILE{$f_{\phi}$ has not converged}
\STATE Update $\phi$ by descending along $\nabla_{\phi}L_{\mathrm{stu}}(\phi)$ defined in~\eqref{eq:distillation_loss}
\ENDWHILE
\RETURN $\phi$
\end{algorithmic}
\end{algorithm}

\textbf{Iterative refinement of noisy-domain pseudo-pairs.}
Given the current student denoiser $f_{\phi}$, a natural extension is to refine the pseudo-supervision for each real noisy image using its denoising output. Accordingly, we update the noisy-domain pseudo-pair distribution as
\begin{equation}
\label{eq:noisy_pseudo_pairs}
p_{\mathrm{n}}(\hat{\rvx}, \rvy) \gets q_{Y}(\rvy) \cdot \delta(\hat{\rvx} - f_{\phi}(\rvy)).
\end{equation}
We then iteratively apply~\cref{alg:mmd} with the refined pseudo-pair distributions, yielding the \emph{Iterative Multi-Mask Distillation} (IMMD) procedure, as summarized in~\cref{alg:immd}. We refer to the resulting unpaired image denoising method as \emph{Learn from Unpaired Data with Iterative Multi-Mask Distillation} (LUD-IMMD).

\begin{algorithm}[tb]
\caption{Iterative Multi-Mask Distillation (IMMD)}
\label{alg:immd}
\begin{algorithmic}[1]
\REQUIRE Unpaired clean-image distribution $q_X$ and noisy-image distribution $q_Y$; maximum mask ratio $r_{\mathrm{max}}$; number of refinement rounds $T$
\ENSURE Student denoiser parameters $\phi^{(T)}$
\STATE Randomly initialize the denoiser parameters $\phi^{(0)}$
\STATE Define the clean-domain pseudo-pair distribution as $p_{\mathrm{c}}(\rvx,\hat{\rvy}) \gets q_X(\rvx)p_{\mathrm{c2n}}(\hat{\rvy}\mid\rvx)$
\FOR{$t=1,2,\ldots,T$}
\STATE Define the noisy-domain pseudo-pair distribution as $p_{\mathrm{n}}(\hat{\rvx},\rvy) \gets q_Y(\rvy)p_{\mathrm{n}}^{(t)}(\hat{\rvx}\mid\rvy)$, where $p_{\mathrm{n}}^{(t)}(\hat{\rvx}\mid\rvy) = p_{\mathrm{n2n}}(\hat{\rvx}\mid\rvy)$ if $t = 1$ else $\delta (\hat{\rvx}-f_{\phi^{(t-1)}}(\rvy))$
\STATE Update the student denoiser as $\phi^{(t)} \gets \mathrm{MMD} ( p_{\mathrm{c}}, p_{\mathrm{n}}, r_{\mathrm{max}}, \theta_{\mathrm{init}}=\phi^{(t-1)})$
\ENDFOR
\RETURN $\phi^{(T)}$
\end{algorithmic}
\end{algorithm}

\section{Experiments}
\label{sec:experiments}

In this section, we evaluate LUD-IMMD on real-world photographic and cryo-EM image denoising tasks. We further conduct ablation studies to validate the effectiveness of the key components of our method, including the noisy-domain pseudo-supervision construction, the multi-mask strategy, and the iterative self-distillation strategy.

\subsection{Denoising on Real-World Benchmarks}

In this part, we evaluate LUD-IMMD on real-world photographic denoising task.

\textbf{Experimental setup.}
We use SIDD-Medium~\cite{abdelhamed2018sidd} as the training dataset, which contains 320 clean--noisy image pairs captured by five smartphone cameras under multiple ISO settings. To construct an unpaired training setting, we extract 300 patches of size $512\times512$ from each image pair, resulting in a total of 96,000 patch pairs. We then randomly split these patch pairs into two equally sized subsets. The clean patches from the first subset constitute the clean domain, while the noisy patches from the second subset constitute the noisy domain. The joint-distribution generative model LUD-MSR is trained following the protocol in~\cite{zou2026ludmsr}.

For LUD-IMMD, we adopt NAFNet~\cite{chen2022nafnet} as the denoiser backbone and train it according to~\cref{alg:immd}, with the maximum mask ratio set to $r_{\mathrm{max}}=0.4$ and the number of refinement rounds set to $T=4$. For evaluation, we report PSNR and SSIM on four real-world benchmarks: the SIDD validation and benchmark sets~\cite{abdelhamed2018sidd}, the DND benchmark~\cite{plotz2017dnd}, and the PolyU dataset~\cite{xu2018polyu}.

\textbf{Training details.}
Each round of~\cref{alg:immd} involves training a teacher denoiser followed by a student denoiser. We train the teacher denoiser for 250k iterations and the student denoiser for 150k iterations. For both stages, we use the AdamW optimizer~\cite{loshchilov2019adamw} with $\beta_1=\beta_2=0.9$ and zero weight decay. The batch size is set to 8, and training patches of size $128\times128$ are used with standard geometric augmentations. The initial learning rates are set to $4\times10^{-4}$ for the teacher denoiser and $10^{-4}$ for the student denoiser, both of which are decayed to $10^{-7}$ using cosine annealing~\cite{loshchilov2017sgdr}. We set the hyperparameter in~\eqref{eq:masked_loss} to $\lambda=3\times10^{-2}$ in the first IMMD round and $\lambda=1.0$ in all subsequent rounds.

\textbf{Compared methods.}
We compare LUD-IMMD against representative self-supervised denoising methods~\cite{pang2021recorrupted,neshatavar2022cvf,lee2022apbsn,li2023spatially,li2023sdap,wang2023lgbpn,jang2023puca,fan2024complementary,chen2023atbsn} and unpaired denoising methods~\cite{jang2021c2n,zheng2023learn,zou2026ludmsr,lin2023unsupervised,chihaoui2025unsupervised}. For additional reference, we also report the performance of model-based methods~\cite{dabov2007bm3d,gu2014wnnm} and fully supervised methods~\cite{zhang2017dncnn,yue2019vdn,zamir2022restormer}.

\begin{figure}
\centering
\includegraphics[width=\textwidth]{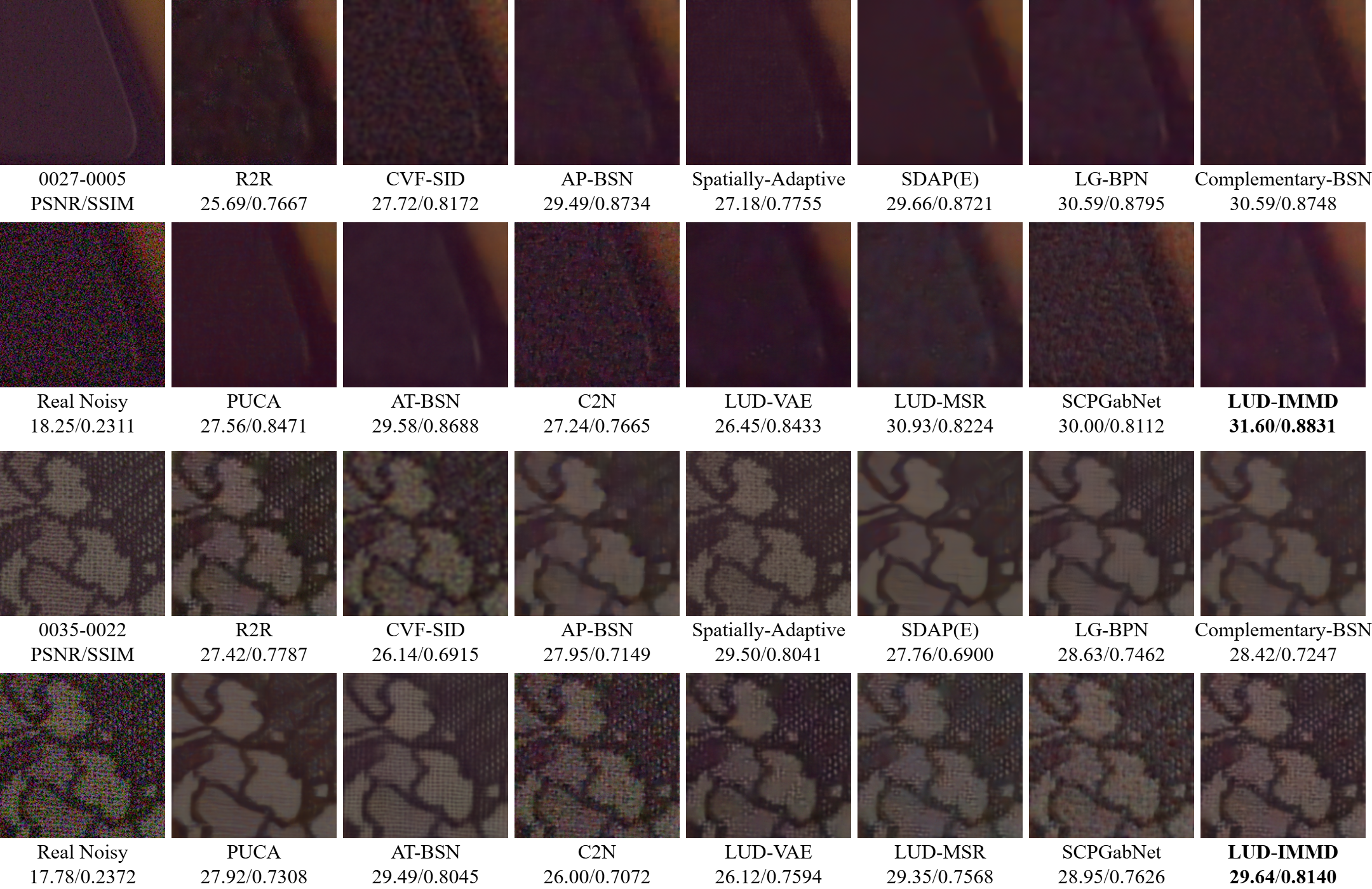}
\caption{Visual comparison of denoising results on the SIDD validation set.}
\label{fig:visual_denoise}
\end{figure}

\textbf{Results.}
As reported in~\cref{tab:real_denoising}, LUD-IMMD substantially outperforms the evaluated self-supervised and unpaired denoising methods. We attribute these improvements to the realistic pseudo-pair construction in both the clean and noisy domains, together with the proposed masking-based correction strategy, which enables more effective use of unpaired data for denoiser training. As shown in~\cref{fig:visual_denoise}, compared with other methods, LUD-IMMD effectively suppresses background noise while preserving fine textures and avoiding conspicuous artifacts.

\begin{table*}
\caption{Quantitative comparisons of real-world denoising methods.}
\label{tab:real_denoising}
\centering
\resizebox{\linewidth}{!}{
\begin{tabular}{llcccccccc}
\toprule
\multirow{2}{*}{Type} & \multirow{2}{*}{Methods}
& \multicolumn{2}{c}{SIDD Validation}
& \multicolumn{2}{c}{SIDD Benchmark}
& \multicolumn{2}{c}{DND}
& \multicolumn{2}{c}{PolyU} \\
\cmidrule(lr){3-4}
\cmidrule(lr){5-6}
\cmidrule(lr){7-8}
\cmidrule(lr){9-10}
& & PSNR & SSIM & PSNR & SSIM & PSNR & SSIM & PSNR & SSIM \\
\midrule

\multirow{2}{*}{Non-Learning}
& BM3D
& 25.71 & 0.576
& 25.65 & 0.685
& 34.51 & 0.851
& -- & -- \\
& WNNM
& 26.05 & 0.592
& 25.78 & 0.809
& 34.67 & 0.865
& -- & -- \\

\midrule

\multirow{3}{*}{Supervised}
& DnCNN
& 37.73 & 0.943
& 37.61 & --
& 38.73 & 0.945
& -- & -- \\
& VDN
& 39.29 & 0.956
& 39.26 & --
& 39.38 & 0.952
& 37.54 & 0.981 \\
& Restormer
& 39.93 & 0.960
& 40.02 & --
& 40.03 & 0.956
& 37.63 & 0.979 \\

\midrule

\multirow{9}{*}{Self-Supervised}
& R2R
& 35.04 & 0.844
& 34.78 & --
& 37.61 & 0.937
& 37.17 & 0.973 \\
& CVF-SID
& 34.51 & 0.941
& 35.03 & 0.856
& 36.31 & 0.923
& 33.07 & 0.953 \\
& AP-BSN+R$^3$
& 36.74 & 0.934
& 36.51 & 0.872
& 38.09 & 0.937
& 36.54 & 0.977 \\
& Spatially-Adaptive
& 37.39 & 0.934
& 37.85 & 0.879
& 38.18 & 0.938
& 37.13 & 0.980 \\
& SDAP (E)
& 37.30 & 0.939
& 37.64 & 0.882
& 37.86 & 0.937
& 36.16 & 0.974 \\
& LG-BPN
& 37.32 & 0.886
& 37.67 & 0.887
& 38.43 & 0.942
& 35.24 & 0.970 \\
& PUCA
& 37.49 & 0.880
& 37.93 & 0.882
& 38.83 & 0.942
& 37.50 & 0.981 \\
& Complementary-BSN
& 37.51 & 0.885
& 37.05 & 0.881
& 38.24 & 0.940
& 36.79 & 0.978 \\
& AT-BSN (D)
& 37.88 & 0.946
& 38.14 & 0.891
& 38.29 & 0.939
& 36.86 & 0.978 \\

\midrule

\multirow{6}{*}{Unpaired}
& C2N
& 35.36 & 0.932
& 35.34 & 0.806
& 37.28 & 0.924
& 37.07 & 0.978 \\
& LUD-VAE
& 34.91 & 0.944
& 35.49 & 0.883
& 37.60 & 0.933
& 33.68 & 0.960 \\
& LUD-MSR
& 36.81 & 0.931
& 37.20 & 0.890
& 38.54 & 0.942
& 37.44 & 0.977 \\
& SCPGabNet
& 36.53 & 0.927
& 36.98 & 0.875
& 38.11 & 0.939
& 37.11 & 0.979 \\
& MID
& 38.05 & 0.949
& 38.03 & \textbf{0.906}
& 38.38 & 0.942
& -- & -- \\
& LUD-IMMD
& \textbf{38.72} & \textbf{0.954}
& \textbf{38.42} & \textbf{0.906}
& \textbf{38.95} & \textbf{0.948}
& \textbf{37.94} & \textbf{0.982} \\
\bottomrule
\end{tabular}
}
\end{table*}

\subsection{Denoising on Cryo-EM Images}

We next evaluate LUD-IMMD on both synthetic and real-world cryo-EM image denoising tasks.

\textbf{Experimental setup.}
We construct the training data following the protocol in~\cite{zou2026ludmsr}. For the synthetic experiments, we use the structures 6HVR, 7ZJW, and 8UTJ from the Protein Data Bank (PDB)~\cite{berman2000pdb} and generate simulated 2D projections of these structures as clean domain samples. To construct unpaired data, we generate noisy domain samples using different projection orientations and further corrupt them with zero-mean Gaussian noise with standard deviation $\sigma = 60$. We evaluate denoising performance using MSE, PSNR, SSIM, and normalized cross-correlation (NCC).
For the real-world experiments, we consider three cryo-EM datasets: EMPIAR-10025~\cite{campbell2015proteasome}, EMPIAR-10028~\cite{wong2014emetine}, and EMPIAR-10077~\cite{fischer2016selb}. We use 6HVR, 7ZJW, and 8UTJ as the corresponding reference structures, respectively, and generate clean-domain samples from random projections of these structures. Since paired ground-truth clean images are unavailable, we evaluate denoising performance using Fr\'echet Inception Distance (FID)~\cite{heusel2017fid} and Kernel Inception Distance (KID)~\cite{binkowski2018kid}, compared between the distributions of the denoised particles and the corresponding clean domain samples.

\textbf{Training details.}
We adopt the same training pipeline across all synthetic and real-world experiments. We first train LUD-MSR as the joint-distribution generative model following the protocol in~\cite{zou2026ludmsr}. We then set the maximum mask ratio in~\cref{alg:immd} to $r_{\mathrm{max}}=0.3$ and perform $T=2$ refinement rounds. The teacher and student denoisers are trained using the same configuration, each for 300k iterations with the AdamW optimizer, $\beta_{1}=0.9$, $\beta_{2}=0.999$, zero weight decay, and a batch size of $4$. The initial learning rate is set to $10^{-4}$ and decayed to $10^{-7}$ using cosine annealing. The hyperparameter in~\eqref{eq:masked_loss} is set to $\lambda=10^{-2}$ for EMPIAR-10025 and EMPIAR-10077, and to $\lambda=10^{-1}$ for EMPIAR-10028.

\textbf{Compared methods.}
We compare LUD-IMMD with representative cryo-EM denoising methods, including three model-based approaches: low-pass filtering, the fast Gaussian binomial filter~\cite{haddad1991class}, and BM3D~\cite{dabov2007bm3d}; and two learning-based approaches: Topaz~\cite{bepler2020topaz} and LUD-MSR~\cite{zou2026ludmsr}.

\begin{table}
\centering
\caption{Quantitative comparison of synthetic cryo-EM image denoising results.}
\label{tab:synthetic_cryo-em_dn}
\resizebox{\linewidth}{!}
{
\begin{tabular}{l|cccccc}
\toprule
Metrics & Low-Pass & Gaussian~\cite{haddad1991class} & BM3D~\cite{dabov2007bm3d} & Topaz~\cite{bepler2020topaz} & LUD-MSR~\cite{zou2026ludmsr} & LUD-IMMD \\
\midrule
MSE~$\downarrow$ & 1270.80 & 1270.87 & 1356.12 & 1342.54 & 940.90 & \textbf{894.64} \\
PSNR~$\uparrow$ & 33.91 & 33.90 & 33.61 & 33.65 & 35.26 & \textbf{35.48} \\
SSIM~$\uparrow$ & 0.7197 & 0.6993 & 0.6389 & 0.6822 & 0.8877 & \textbf{0.8927} \\
NCC~$\uparrow$ & 0.9284 & 0.9264 & 0.9123 & 0.9194 & 0.9419 & \textbf{0.9462} \\
\bottomrule
\end{tabular}
}
\end{table}

\begin{figure}
\centering
\includegraphics[width=\linewidth]{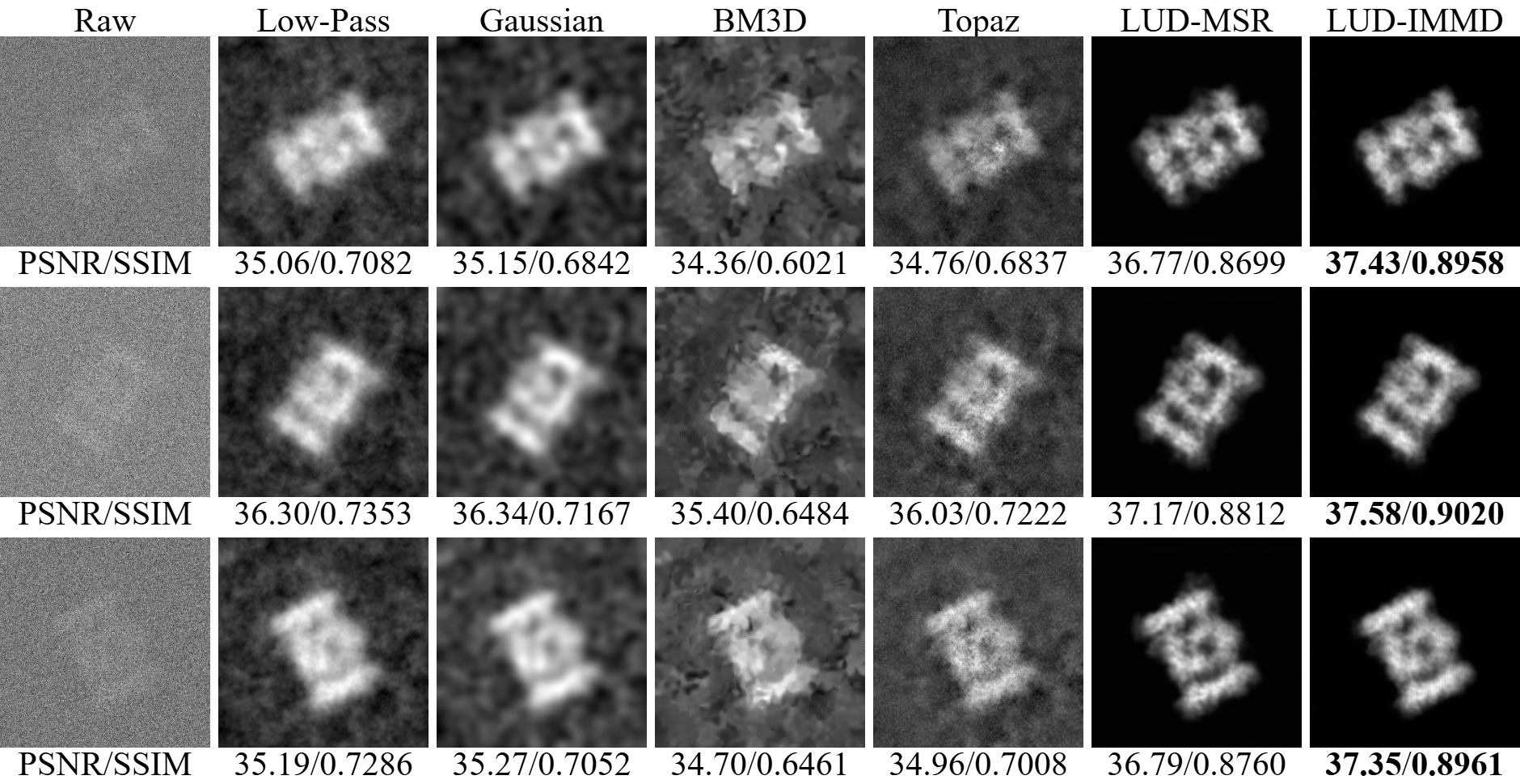}
\caption{Visual comparison of synthetic cryo-EM denoising results.}
\label{fig:visual_synthetic_cryo-EM_dn}
\end{figure}

\begin{figure}
\centering
\includegraphics[width=\linewidth]{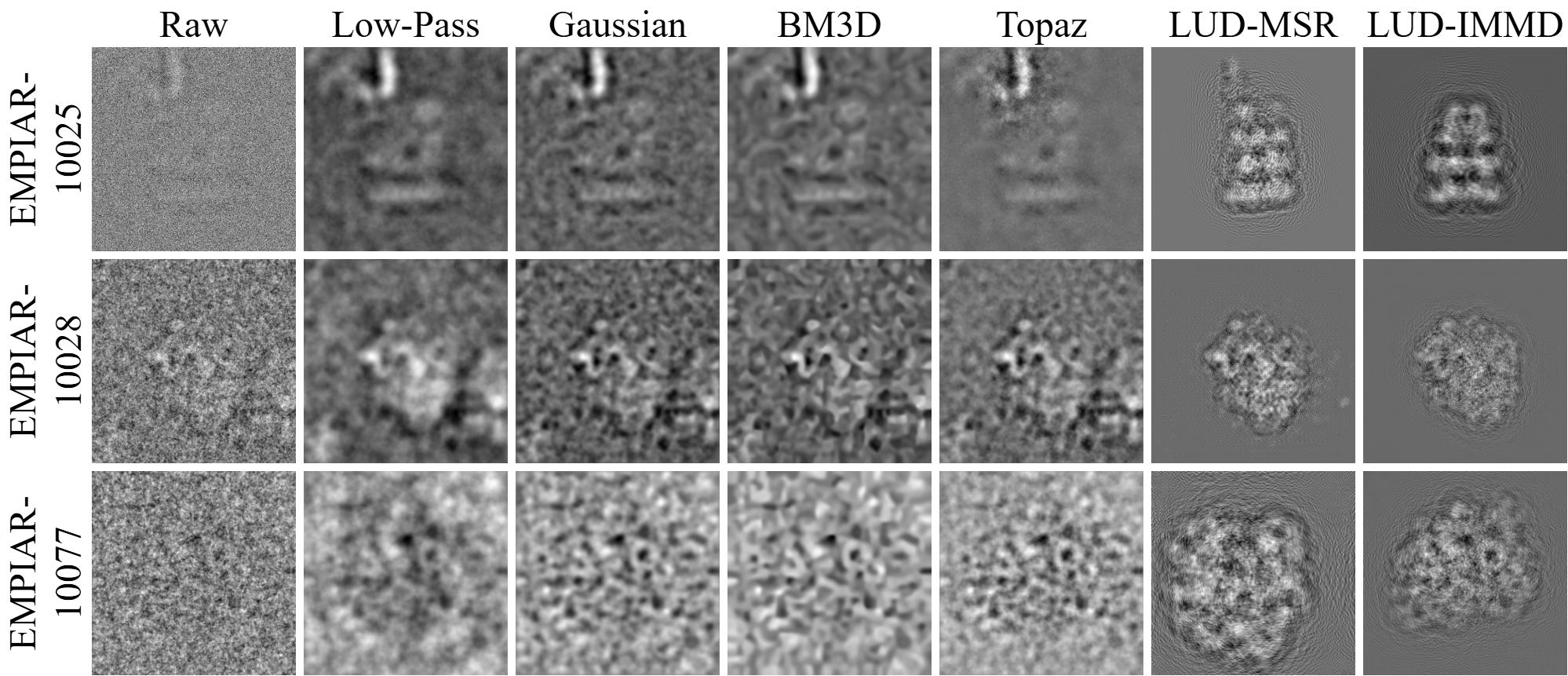}
\caption{Visual comparison of real-world cryo-EM denoising results.}
\label{fig:visual_cryo-EM_dn}
\end{figure}

\textbf{Results.}
The quantitative and qualitative results on the synthetic experiments are presented in~\cref{tab:synthetic_cryo-em_dn} and~\cref{fig:visual_synthetic_cryo-EM_dn}, respectively. The results show that LUD-IMMD achieves high structural fidelity while more effectively suppressing background noise.
For the real-world experiments, as shown in~\cref{tab:cryo-em_dn}, LUD-IMMD achieves substantially lower FID and KID scores, indicating a smaller distributional discrepancy between the denoised particles and the clean domain samples. The visual comparisons in~\cref{fig:visual_cryo-EM_dn} further demonstrate that LUD-IMMD preserves particle structures more faithfully. In contrast, the model-based methods and Topaz leave substantial residual noise, whereas LUD-MSR introduces artifacts and fails to preserve structural details under extremely low signal-to-noise ratio conditions. These results further demonstrate the effectiveness of the training strategies introduced in LUD-IMMD.

\begin{table}
\centering
\caption{Quantitative comparison of real-world cryo-EM image denoising results.}
\label{tab:cryo-em_dn}
\resizebox{\linewidth}{!}
{
\begin{tabular}{lcccccc}
\toprule
\multirow{2}{*}{Method} & \multicolumn{2}{c}{EMPIAR-10025} & \multicolumn{2}{c}{EMPIAR-10028} & \multicolumn{2}{c}{EMPIAR-10077} \\
\cmidrule(lr){2-3}
\cmidrule(lr){4-5}
\cmidrule(lr){6-7}
& FID~$\downarrow$ & KID ($\times 10^{3}$)~$\downarrow$ & FID~$\downarrow$ & KID ($\times 10^{3}$)~$\downarrow$ & FID~$\downarrow$ & KID ($\times 10^{3}$)~$\downarrow$ \\
\midrule
Low-Pass & 320.69 & 495.80 $\pm$ 0.43 & 340.50 & 541.73 $\pm$ 0.31 & 385.96 & 632.56 $\pm$ 0.88 \\
Gaussian~\cite{haddad1991class} & 359.97 & 569.62 $\pm$ 0.56 & 343.53 & 559.26 $\pm$ 0.35 & 397.31 & 659.78 $\pm$ 0.74 \\
BM3D~\cite{dabov2007bm3d} & 381.09 & 601.63 $\pm$ 0.46 & 355.64 & 578.43 $\pm$ 0.35 & 446.02 & 743.91 $\pm$ 0.73 \\
Topaz~\cite{bepler2020topaz} & 286.14 & 433.89 $\pm$ 0.52 & 302.22 & 482.94 $\pm$ 0.36 & 373.25 & 617.48 $\pm$ 0.86 \\
LUD-MSR~\cite{zou2026ludmsr} & 39.31 & 34.70 $\pm$ 0.42 & 73.66 & 109.21 $\pm$ 0.20 & 6.57 & 5.24 $\pm$ 0.12 \\
LUD-IMMD & \textbf{20.92} & \textbf{19.61 $\pm$ 0.23} & \textbf{28.21} & \textbf{39.26 $\pm$ 0.11} & \textbf{2.92} & \textbf{1.44 $\pm$ 0.04} \\
\bottomrule
\end{tabular}
}
\end{table}

\subsection{Ablation Studies}
\label{sec:ablation}

In this section, we evaluate the contributions of the key components of LUD-IMMD, including: (i) the initial noisy-domain pseudo-pair construction strategy~\eqref{eq:noisy_domain_pair0}; (ii) the multi-mask strategy~\eqref{eq:masked_loss}; (iii) the self-distillation strategy~\eqref{eq:distillation_loss}; and (iv) the noisy-domain pseudo-pair refinement strategy~\eqref{eq:noisy_pseudo_pairs}. All ablation results are reported on the SIDD validation set.

\begin{figure}
\centering
\includegraphics[width=0.6\textwidth]{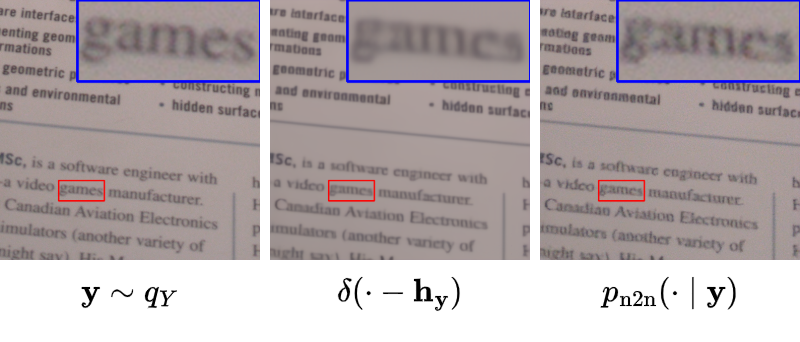}
\caption{Comparison of a real noisy image $\rvy \sim q_{Y}$, its MSR output $\rvh_{\rvy}$, and $\rvy_{\mathrm{g}} \sim p_{\mathrm{n2n}}(\cdot \mid \rvy)$.}
\label{fig:ablation_pseudo_pairs}
\end{figure}

\textbf{Initial noisy-domain pseudo-pair construction strategy.}
We compare our initial noisy-domain pseudo-pair construction strategy $p_{\mathrm{n}}(\rvy_{\mathrm{g}},\rvy)=q_Y(\rvy)p_{\mathrm{n2n}}(\rvy_{\mathrm{g}}\mid\rvy)$ with two alternatives: (i) training without noisy-domain pseudo-pairs; and (ii) using the MSR output $\rvh_{\rvy}=h(\rvy)$ as pseudo-supervision for $\rvy$. As shown in~\cref{tab:ablation_pseudo-pairs}, our strategy achieves the best performance. We attribute this improvement to (i) the direct incorporation of real noisy observations into denoiser training; and (ii) the use of more appropriate pseudo-supervision for real noisy images, where the MSR proxy suffers from blurring and aliasing artifacts as illustrated in~\cref{fig:ablation_pseudo_pairs} and thus provides insufficient guidance for high-frequency restoration. Further evaluations of the initial pseudo-pair construction strategy are provided in~\cref{appendix:noisy_generation}.

\begin{table}
\centering
\caption{Ablation study on the initial noisy-domain pseudo-pair construction strategies.}
\label{tab:ablation_pseudo-pairs}
\begingroup
\footnotesize
\begin{tabular}{cccc}
\toprule
$p_{\mathrm{n}}(\hat{\rvx}, \rvy)$ & Null & $q_{Y}(\rvy) p_{\mathrm{n2n}}(\hat{\rvx} \mid \rvy)$ & $q_{Y}(\rvy) \delta(\hat{\rvx} - \rvh_{\rvy})$ \\
\midrule
PSNR/SSIM & 37.45/0.946 & \textbf{37.60}/\textbf{0.949} & 37.55/0.947 \\
\bottomrule
\end{tabular}
\endgroup
\end{table}

\textbf{Multi-mask strategy.}
We evaluate the multi-mask strategy~\eqref{eq:masked_loss} by comparing different settings of $r_{\mathrm{max}}$ and against a fixed-mask variant, in which the mask ratio is always set to $r_{\mathrm{max}}$. In this experiment, the denoising result is obtained via
\begin{equation}
\label{eq:infer_random}
\E_{r, \, \rho_r(\rvm)} f_{\theta}(\rvm\odot\rvy) \approx \frac{1}{K}\sum_{k=1}^{K} f_{\theta}(\rvm_k\odot\rvy),
\end{equation}
with $K=2$ mask samples. Specifically, $\rvm_k\sim\rho_{r_k}$, where $r_k\sim\mathrm{Unif}(\cdot\mid 0,r_{\mathrm{max}})$ for the multi-mask strategy and $r_k=r_{\mathrm{max}}$ for the fixed-mask variant. As shown in~\cref{tab:ablation_masking}, the multi-mask strategy outperforms the fixed-mask variant, with the best performance achieved at $r_{\mathrm{max}}=0.4$.

\begin{table*}[t]
\centering
\caption{Ablation study on the multi-mask strategy.}
\label{tab:ablation_masking}
\resizebox{\textwidth}{!}{
\begin{tabular}{lcccccccccc}
\toprule
\multirow{2}{*}{Strategy}
& \multirow{2}{*}{Metric}
& \multicolumn{9}{c}{$r_{\mathrm{max}}$} \\
\cmidrule(lr){3-11}
& 
& 0.0 & 0.1 & 0.2 & 0.3 & 0.4 & 0.5 & 0.6 & 0.7 & 0.8 \\
\midrule
\multirow{2}{*}{Multi-mask}
& PSNR
& 37.60 & 37.72 & 37.82 & 37.95
& \textbf{38.05}
& 37.99 & 37.97 & 37.79 & 37.68 \\
& SSIM
& 0.9488 & 0.9489 & 0.9497 & 0.9503
& \textbf{0.9509}
& 0.9508 & 0.9502 & 0.9500 & 0.9505 \\
\midrule
\multirow{2}{*}{Fixed-mask}
& PSNR
& 37.60 & 37.74 & 37.81 & 37.72
& 37.80
& 37.67 & 37.59 & 37.58 & 37.34 \\
& SSIM
& 0.9488 & 0.9499 & 0.9502 & 0.9494
& 0.9502
& 0.9495 & 0.9481 & 0.9486 & 0.9464 \\
\bottomrule
\end{tabular}
}
\end{table*}

\textbf{Self-distillation strategy.}
We evaluate the self-distillation strategy~\eqref{eq:distillation_loss} by comparing the distilled student denoiser with its teacher denoiser, whose predictions are obtained using~\eqref{eq:infer_random} with different values of $K$. As shown in~\cref{tab:ablation_distill}, the student denoiser outperforms the teacher denoiser while requiring only a single network evaluation at inference.

\begin{table}[tb]
\caption{Ablation study on the self-distillation strategy.}
\label{tab:ablation_distill}
\centering
\begingroup
\footnotesize
\begin{tabular}{cccccccc}
\toprule
& \multirow{2}{*}{Student} & \multicolumn{6}{c}{Teacher} \\
\cmidrule(lr){3-8}
& & $K=1$ & $K=2$ & $K=3$ & $K=4$ & $K=5$ & $K=6$ \\
\midrule
PSNR & \textbf{38.17} & 37.99 & 38.05 & 38.07 & 38.08 & 38.09 & 38.09 \\
SSIM & \textbf{0.9519} & 0.9503 & 0.9509 & 0.9510 & 0.9511 & 0.9511 & 0.9512 \\
\bottomrule
\end{tabular}
\endgroup
\end{table}

\textbf{Noisy-domain pseudo-pair refinement strategy.}
We evaluate the noisy-domain pseudo-pair refinement strategy~\eqref{eq:noisy_pseudo_pairs} by comparing the performance across different numbers of refinement rounds. As shown in~\cref{tab:trend_val_test}, the overall denoising performance improves progressively with refinement, while the gains become marginal after the fourth round. We therefore set the maximum number of refinement rounds in~\cref{alg:immd} to $T=4$ for the photographic denoising task.

\begin{table*}
\centering
\footnotesize
\caption{Ablation study of the noisy-domain pseudo-pair refinement strategy. The best and second-best results are highlighted in \textbf{bold} and \underline{underlined}, respectively.}
\label{tab:trend_val_test}
\begingroup
\footnotesize
\begin{tabular}{ccccccccc}
\toprule
\multirow{2}{*}{Round} & \multicolumn{2}{c}{SIDD validation} & \multicolumn{2}{c}{SIDD benchmark} & \multicolumn{2}{c}{DND} & \multicolumn{2}{c}{PolyU} \\
\cmidrule(lr){2-3} \cmidrule(lr){4-5} \cmidrule(lr){6-7} \cmidrule(lr){8-9}
& PSNR & SSIM & PSNR & SSIM & PSNR & SSIM & PSNR & SSIM \\
\midrule
1 & 38.17 & 0.9519 & 37.90 & 0.8983 & \textbf{39.06} & 0.9464 & 37.90 & 0.9812 \\
2 & 38.58 & 0.9529 & 37.88 & 0.8990 & 38.78 & 0.9476 & 37.48 & 0.9799 \\
3 & 38.67 & \underline{0.9534} & \textbf{38.42} & \textbf{0.9057} & 38.89 & \textbf{0.9486} & 37.85 & 0.9814 \\
4 & \underline{38.72} & \textbf{0.9537} & \textbf{38.42} & \textbf{0.9057} & \underline{38.95} & 0.9483 & \underline{37.94} & \underline{0.9817} \\
5 & \textbf{38.73} & \textbf{0.9537} & \underline{38.37} & \underline{0.9049} & 38.93 & \underline{0.9484} & \textbf{38.01} & \textbf{0.9820} \\
\bottomrule
\end{tabular}
\endgroup
\end{table*}

\section{Analysis}
\label{sec:analysis}

In this section, we analyze the theoretical effectiveness of the multi-mask strategy introduced in~\cref{subsec:multi_masking}. Throughout the following analysis, for mappings $g, \tilde{g}: \sR \to \sR$, we write $g \lesssim{} \tilde{g}$ if there exist constants $C_{0} > 0$ and $C > 0$ such that $g(x) \leq{} C_{0} + C \, \tilde{g}(x)$. For probability distributions $\mu$ and $\nu$ on $\sR^{n}$, the 2-Wasserstein distance is defined as $\gW_2(\mu,\nu) = \inf_{\pi\in\Pi(\mu,\nu)} \sqrt{\E_{\pi(\rvu, \rvv)} \|\rvu-\rvv\|_{2}^{2}}$, where $\Pi(\mu,\nu)$ denotes the set of couplings on $\sR^{n} \times \sR^{n}$ with marginals $\mu$ and $\nu$. We impose the following regularity assumptions throughout the analysis.

\begin{assumption}
\label{assump:basic_assumptions}
Let $f_{\theta}=\big(f_{\theta,1},\ldots,f_{\theta,n} \big)^{\top}:\sR^{n}\to\sR^{n}$ denote the parameterized denoiser. Unless otherwise stated, we impose the following conditions:

(i) $f_{\theta}$ is $L_f$-Lipschitz continuous.

(ii) There exists $B>0$ such that $\|f_{\theta}(\rvy)-\rvx\|_{2}\leq B$ a.s. for $(\rvx,\rvy)\sim q_{X,Y}$ and $(\rvx,\rvy)\sim p_{\mathrm{c}}$, where $p_{\mathrm{c}}$ is defined in~\eqref{eq:clean_domain_pair}.

(iii) $\mJ_{\theta}(\vx) := \nabla_{\theta}f_{\theta}(\vx)$ is uniformly bounded and $L_J$-Lipschitz continuous.

(iv) Let $\mJ_{f_{\theta}}(\vx) := \nabla_{\vx}f_{\theta}(\vx)$. There exists $M>0$ such that, for every $\mA\in\sR^{n\times n}$ and $\vu,\vw\in\sR^n$,
\begin{align*}
& \sup_{\vx, \theta} \|\nabla_{\theta} \Tr (\mJ_{f_{\theta}}(\vx) \mA )\|_{2} 
\leq{} M \, \|\mA\|_{2}, \\
& \sup_{\vx, \theta} \big\|\nabla_{\theta} \sum_{i=1}^{n} w_{i}\vu^{\top} \nabla_{\vx}^{2} f_{\theta,i}(\vx) \vu \big\|_{2} 
\leq{} M \, \|\vu\|_{2}^{2} \, \|\vw\|_{2}.
\end{align*}

(v) The noisy-image distribution $q_{Y}$ has a finite second moment.
Moreover, for $(\rvx,\rvy)\sim q_{X,Y}$ and $\rvy_{\mathrm{g}} \sim p_{\mathrm{n2n}}(\cdot \mid \rvy)$ defined in~\eqref{eq:n2n_pipeline}, the noise components $\rvn = \rvy - \rvx$ and $\rvn_{\mathrm{g}} = \rvy_{\mathrm{g}} - \rvx$ satisfy $\E[\|\rvn\|_{2}^{4}] <{} \infty$, $\E[\rvn_{\mathrm{g}} \mid \rvx]=\mathbf{0}$, and $\E [\|\rvn_{\mathrm{g}}\|_{2}^{2}] < \infty$.
\end{assumption}
The assumptions on $f_{\theta}$ are compatible with standard neural network architectures equipped with smooth activation functions, including UNets, ResNets, and Transformers, provided that the inputs and model parameters are bounded.

\subsection{Effectiveness of random masking in training-gradient alignment}

In this part, we analyze how imperfections in pseudo-pairs from the clean and noisy domains induce biases in the denoiser's training gradients relative to the gradient of the ideal supervised objective, defined as
\begin{equation}
\label{eq:n2c_grad} 
\vg_{\mathrm{real}}^{\theta} ={} \nabla_{\theta} \E_{q_{X,Y}(\rvx,\rvy)} \|f_{\theta}(\rvy)-\rvx\|_{2}^{2},
\end{equation}
and demonstrate the effectiveness of the random masking strategy in mitigating these biases.

\begin{proposition}
\label{prop:clean_grad_bias}
Assume that the conditions in~\cref{assump:basic_assumptions} hold.

(i) Let $\vg_{\mathrm{c}}^{\theta} ={} \nabla_{\theta}\E_{p_{\mathrm{c}}(\rvx, \hat{\rvy})} \|f_{\theta}(\hat{\rvy}) - \rvx\|_{2}^{2}$ denote the training gradient of the clean-domain objective, where $p_{\mathrm{c}}$ is defined in~\eqref{eq:clean_domain_pair}, and let $\vg_{\mathrm{real}}^{\theta}$ defined in~\eqref{eq:n2c_grad} denote the gradient of the ideal supervised objective. Then,
\begin{equation}
\label{eq:generalization_error}
\|\vg_{\mathrm{real}}^{\theta} - \vg_{\mathrm{c}}^{\theta}\|_{2}
\lesssim{} \E_{q_X(\rvx)} \gW_{2}\big( p_{\mathrm{c2n}}(\cdot \mid \rvx), q_{Y\mid X}(\cdot \mid \rvx) \big).
\end{equation}

(ii) For any $\rvx \sim q_{X}$ and mask ratio $r \in [0,1]$, let $p_{\mathrm{c2n}}^{(r)}(\cdot \mid \rvx)$ and $q_{Y\mid X}^{(r)}(\cdot \mid \rvx)$ denote the conditional distributions of $\hat{\rvy}^{(r)} = \rvm \odot \hat{\rvy}$ and $\rvy^{(r)} = \rvm \odot \rvy$, respectively, where $\hat{\rvy} \sim p_{\mathrm{c2n}}(\cdot \mid \rvx)$, $\rvy \sim q_{Y\mid X}(\cdot \mid \rvx)$, and $\rvm \sim \rho_{r}$. Then,
\begin{equation}
\label{eq:mask_dist_effect}
\gW_{2}\big(p_{\mathrm{c2n}}^{(r)}(\cdot \mid \rvx), q_{Y\mid X}^{(r)}(\cdot \mid \rvx)\big) 
\leq{} \sqrt{1-r} \cdot \gW_{2}\big(p_{\mathrm{c2n}}(\cdot \mid \rvx), q_{Y\mid X}(\cdot \mid \rvx)\big).
\end{equation}
\end{proposition}

\begin{proposition}
\label{prop:noisy_grad_bias}
For a pair $(\rvy_{\mathrm{g}}, \rvy) \sim p_{\mathrm{n}}$, where $p_{\mathrm{n}}$ is defined in~\eqref{eq:noisy_domain_pair0}, let $\rvx \sim q_{X \mid Y}(\cdot \mid \rvy)$ denote the underlying latent clean image. Define the corresponding noise components as $\rvn = \rvy - \rvx$ and $\rvn_{\mathrm{g}} = \rvy_{\mathrm{g}} - \rvx$. Assume that the conditions in \cref{assump:basic_assumptions} hold.

(i) Let $\vg_{\mathrm{n}}^{\theta} = \nabla_{\theta} \E_{p_{\mathrm{n}}(\rvy_{\mathrm{g}}, \rvy)} \|f_{\theta}(\rvy) - \rvy_{\mathrm{g}}\|_{2}^{2}$ denote the training gradient of the noisy-domain objective, and let $\vg_{\mathrm{real}}^{\theta}$ defined in~\eqref{eq:n2c_grad} denote the gradient of the ideal supervised objective. Then,
\begin{equation}
\label{eq:n2n_grad_error}
\|\vg_{\mathrm{n}}^{\theta} - \vg_{\mathrm{real}}^{\theta}\|_{2}
\lesssim{} \E_{q_X(\rvx)} \|\Cov(\rvn,\rvn_{\mathrm{g}}\mid\rvx)\|_{2}.
\end{equation}

(ii) For any mask ratio $r \in [0,1]$, let $\rvy^{(r)} = \rvm \odot \rvy$ denote the masked real noisy image, where $\rvm \sim \rho_{r}$, and define the corresponding noise component as $\rvn^{(r)} = \rvy^{(r)} - \rvx$. Then,
\begin{equation}
\label{eq:mask_noise_cov}
\Cov(\rvn^{(r)},\rvn_{\mathrm{g}}\mid\rvx) = (1-r) \cdot \Cov(\rvn,\rvn_{\mathrm{g}}\mid\rvx).
\end{equation}
\end{proposition}

The proofs of the above propositions are provided in \cref{appendix:proof_prop_clean_grad_bias} and \cref{appendix:proof_prop_noisy_grad_bias}, respectively. These results indicate that minimizing the masked clean-domain objective $\E_{p_{\mathrm{c}}^{(r)}(\rvx, \hat{\rvy}^{(r)})} \|f_{\theta}(\hat{\rvy}^{(r)}) - \rvx\|_{2}^{2}$ and the masked noisy-domain objective $\E_{p_{\mathrm{n}}^{(r)}(\rvy_{\mathrm{g}}, \rvy^{(r)})} \|f_{\theta}(\rvy^{(r)}) - \rvy_{\mathrm{g}}\|_{2}^{2}$, where $p_{\mathrm{c}}^{(r)}$ and $p_{\mathrm{n}}^{(r)}$ are defined in~\eqref{eq:masked_clean_joint_dist} and~\eqref{eq:masked_noisy_joint_dist}, respectively, reduces the discrepancy between the resulting training gradients and the gradient of the masked supervised objective
\begin{equation}
\label{eq:masked_supervised_objective}
\E_{q_{X}(\rvx) q_{Y\mid X}^{(r)}(\rvy^{(r)} \mid \rvx)} \|f_{\theta}(\rvy^{(r)}) - \rvx\|_{2}^{2},
\end{equation}
thereby improving training-gradient alignment in the masked domain.

\subsection{The mask-ratio trade-off}

Despite its effectiveness in improving training-gradient alignment in the masked domain, random masking also introduces additional information loss in the noisy inputs. This gives rise to an inherent trade-off in the choice of mask ratio, which we formalize below.

\begin{theorem}
\label{thm:masked_generalization_error_c}
For any mask ratio $r\in[0,1]$, denote the training gradient of the masked clean-domain objective as $\vg_{\mathrm{m-c}}^{\theta}(r) = \nabla_{\theta} \E_{p^{(r)}_{\mathrm{c}}(\rvx, \hat{\rvy}^{(r)})} \|f_{\theta}(\hat{\rvy}^{(r)}) - \rvx\|_{2}^{2}$, and let $\vg_{\mathrm{real}}^{\theta}$ defined in~\eqref{eq:n2c_grad} denote the gradient of the ideal supervised objective. Under~\cref{assump:basic_assumptions}, we have
\begin{equation}
\label{eq:masked_generalization_bound}
\|\vg_{\mathrm{m-c}}^{\theta}(r) - \vg_{\mathrm{real}}^{\theta}\|_{2}
\lesssim{} \sqrt{r} + \sqrt{1-r} \cdot \E_{q_{X}(\rvx)}\gW_{2}\big(p_{\mathrm{c2n}}(\cdot \mid \rvx), q_{Y\mid X}(\cdot \mid \rvx)\big).
\end{equation}
\end{theorem}

\begin{theorem}
\label{thm:masked_generalization_error_n}
For any mask ratio $r\in[0,1]$, denote the training gradient of the masked noisy-domain objective as $\vg_{\mathrm{m-n}}^{\theta}(r) = \nabla_{\theta} \E_{p_{\mathrm{n}}^{(r)}(\rvy_{\mathrm{g}}, \rvy^{(r)})} \|f_{\theta}(\rvy^{(r)}) - \rvy_{\mathrm{g}}\|_{2}^{2}$, and let $\vg_{\mathrm{real}}^{\theta}$ defined in~\eqref{eq:n2c_grad} denote the gradient of the ideal supervised objective. 
Under~\cref{assump:basic_assumptions}, we have
\begin{equation}
\label{eq:m-n2n_grad_error}
\|\vg_{\mathrm{m-n}}^{\theta}(r) - \vg_{\mathrm{real}}\|_{2}
\lesssim{} \sqrt{r} + (1-r) + \gamma(r),
\end{equation}
where $\gamma(r) = \E_{q_{X}(\rvx) \rho_{r}(\rvm)} \|\mathrm{diag}(\rvm) \, \Cov(\rvn, \rvn_{\mathrm{g}} \mid \rvx )\|_{2}$. Specifically,
\begin{equation}
\label{eq:gamma_bound}
\gamma(r) \leq{} \E_{q_{X}(\rvx)} \sqrt{(1-r^{k(\rvx)}) \cdot \big(\sigma_{1}^{2}(\rvx) - \sigma_{k(\rvx)+1}^{2}(\rvx) \big) + (1-r^{n}) \cdot \sigma_{k(\rvx)+1}^{2}(\rvx)},
\end{equation}
where $\sigma_{1}(\rvx) = \cdots = \sigma_{k(\rvx)}(\rvx) > \sigma_{k(\rvx)+1}(\rvx) \geq \cdots \geq \sigma_{n}(\rvx)$ are the singular values of $\Cov(\rvn, \rvn_{\mathrm{g}} \mid \rvx)$ arranged in non-increasing order. Here, $k(\rvx)$ denotes the multiplicity of the largest singular value, $n$ denotes the dimensionality of $\rvx \sim q_{X}$, and we adopt the convention $\sigma_{n+1}(\rvx) = 0$. 
Moreover, if $\underline{k} \leq{} k(\rvx) \leq{} \overline{k}$ for $q_{X}$-a.s. $\rvx$, then
\begin{equation*}
\gamma(r) \leq{} \E_{q_{X}(\rvx)} \sqrt{(1-r^{\overline{k}}) \cdot \big(\sigma_{1}^{2}(\rvx) - \sigma_{\overline{k}+1}^{2}(\rvx) \big) + (1-r^{n}) \cdot \sigma_{\underline{k}+1}^{2}(\rvx)}.
\end{equation*}
\end{theorem}

The proofs of the above theorems are shown in \cref{appendix:proof_masked_generalization_error_c} and \cref{appendix:proof_masked_generalization_error_n}, respectively. While determining the optimal mask ratio is generally intractable in real-world settings, we adopt the multi-mask training strategy in~\eqref{eq:masked_loss}, which uniformly samples $r$ during training to leverage the complementary benefits of different mask ratios, whose effectiveness is validated in~\cref{sec:ablation}.

\begin{remark}
\label{remark:grad_bias_masked_n2p}
The multi-mask strategy remains effective in improving training-gradient alignment when applied to the refined noisy-domain pseudo-pairs in~\eqref{eq:noisy_pseudo_pairs}. For the student denoiser $f_{\phi}$, define $p_{\phi}(\hat{\rvx} \mid \rvy) ={} \delta\big(\hat{\rvx} - f_{\phi}(\rvy)\big)$ and let $\overline{\vg}_{\mathrm{m-n}}^{\theta}(r) = \nabla_{\theta} \E_{q_Y(\rvy)p_{\phi}(\hat{\rvx}\mid\rvy)\rho_r(\rvm)} \|f_{\theta}(\rvm\odot\rvy)-\hat{\rvx}\|_{2}^{2}$ denote the training gradient of the masked noisy-domain objective with refined pseudo-supervision. Under~\cref{assump:basic_assumptions}, the discrepancy between $\overline{\vg}_{\mathrm{m-n}}^{\theta}(r)$ and the ideal supervised gradient $\vg_{\mathrm{real}}^{\theta}$ defined in~\eqref{eq:n2c_grad} satisfies
\begin{equation}
\label{eq:grad_bias_masked_n2p}
\|\overline{\vg}_{\mathrm{m-n}}^{\theta}(r) - \vg_{\mathrm{real}}^{\theta}\|_{2}
\lesssim \sqrt{r} + \sqrt{(1-r) \cdot \E_{q_Y(\rvy)} \gW_{2}^{2}\big( p_{\phi}(\cdot\mid\rvy), q_{X\mid Y}(\cdot\mid\rvy) \big)}.
\end{equation}
The proof is provided in~\cref{appendix:proof_grad_bias_masked_n2p}.
\end{remark}

\section{Conclusion}
\label{sec:conclude}

We propose an unpaired image denoising approach, termed \emph{Learn from Unpaired Data with Iterative Multi-Mask Distillation} (LUD-IMMD),which constructs pseudo-training pairs in both the clean and noisy domains based on our previously proposed probabilistic graphical model. We further introduce a multi-mask correction strategy for imperfect pseudo-pairs and theoretically analyze its effectiveness in mitigating the resulting training-gradient bias of the denoiser. In addition, we develop an iterative self-distillation strategy to improve both denoising performance and inference efficiency. LUD-IMMD achieves superior performance on real-world photographic and cryo-EM denoising tasks, while ablation studies further validate the effectiveness of its key components.


\section*{Acknowledgments}
The authors used ChatGPT to assist with language editing and improve the clarity of this manuscript. All AI-assisted content was carefully reviewed and verified by the authors. The authors assume responsibility for all content.

\appendix

\section{Evaluation of the Initial Noisy-Domain Pseudo-Pair Construction Strategy}
\label{appendix:noisy_generation}

In this section, we further evaluate the statistical properties of the initial noisy-domain pseudo-pairs constructed with random masking, whose distribution is given by
\begin{equation}
\label{eq:masked_noisy_domain_pair}
(\rvy_{\mathrm{g}},\rvy^{(r)}) \sim \E_{q_Y(\rvy)\rho_r(\rvm)} [ p_{\mathrm{n2n}}(\rvy_{\mathrm{g}}\mid\rvy) \cdot \delta(\rvy^{(r)} - \rvm \odot \rvy )].
\end{equation}
In particular, we investigate the statistical dependence between the noise components of the two observations.

\textbf{Experimental setup.}
The experiment is conducted on the SIDD validation set, and we use distance correlation\footnote{Implemented with the \texttt{dcor} package~\cite{ramos2023dcor}}~\cite{szekely2007distance} to assess the statistical dependence between the noise components. Specifically, for each pair $(\rvy_{\mathrm{g}},\rvy^{(r)})$ sampled according to~\eqref{eq:masked_noisy_domain_pair} and its corresponding clean image $\rvx\sim q_{X\mid Y}(\cdot\mid\rvy)$, we partition the noise components $\rvn_{\mathrm{g}}=\rvy_{\mathrm{g}}-\rvx$ and $\rvn^{(r)}=\rvy^{(r)}-\rvx$ into $16\times16$ patches and compute the distance correlation between the corresponding patches. Statistical significance is assessed using a permutation test with 1,000 Monte Carlo permutations, where a $p$-value greater than $0.05$ indicates insufficient evidence to reject the null hypothesis of independence between the two noise components.



\begin{figure}
\centering
\includegraphics[width=\linewidth]{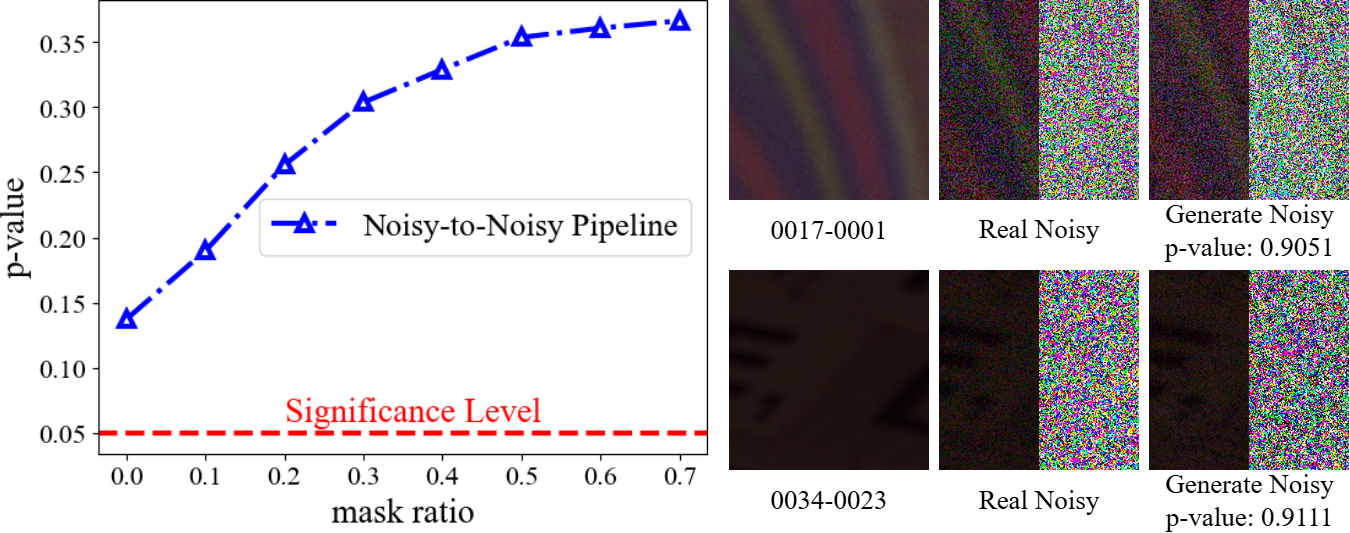}
\caption{Noise dependence analysis of the initial noisy-domain pseudo-pairs. Left: $p$-values of permutation tests based on distance correlation across different mask ratios. Right: representative original and synthesized noise samples from the SIDD validation set.}
\label{fig:analysis_noise_independence}
\end{figure}

\textbf{Results.}
As shown in~\cref{fig:analysis_noise_independence}, the distance-correlation test detects no statistically significant dependence between $\rvn_{\mathrm{g}}$ and $\rvn^{(r)}$ at the significance level $\alpha=0.05$ for any of the tested mask ratios. Moreover, the empirical distance correlation decreases as the mask ratio $r$ increases, suggesting progressively weaker statistical dependence between the two noise components. This trend is consistent with the decay of conditional cross-covariance predicted by~\cref{prop:noisy_grad_bias}(ii).



\section{Proofs of Theoretical Results}
\label{appendix:proofs}

\subsection{Proof of Proposition~\ref{prop:clean_grad_bias}}
\label{appendix:proof_prop_clean_grad_bias}

\begin{proof}[Proof of~\cref{prop:clean_grad_bias}(i)]
Define $\Phi_{\theta}(\vx, \vy) = \mJ_{\theta}(\vy)^{\top}(f_{\theta}(\vy) - \vx)$. We first show that $\Phi_{\theta}(\vx, \cdot)$ is Lipschitz continuous. For any $\vy, \tilde{\vy} \in \sR^{n}$, we have
\begin{align*}
& \|\Phi_{\theta}(\vx, \vy) - \Phi_{\theta}(\vx, \tilde{\vy})\|_{2} \\
\leq{} & \|\mJ_{\theta}(\vy)^{\top} (f_{\theta}(\vy) - \vx ) - \mJ_{\theta}(\vy)^{\top} (f_{\theta}(\tilde{\vy}) - \vx )\|_{2} \\
& + \|\mJ_{\theta}(\vy)^{\top} (f_{\theta}(\tilde{\vy}) - \vx ) - \mJ_{\theta}(\tilde{\vy})^{\top} (f_{\theta}(\tilde{\vy}) - \vx )\|_{2} \\
={} & \|\mJ_{\theta}(\vy)^{\top} (f_{\theta}(\vy) - f_{\theta}(\tilde{\vy}))\|_{2} + \|(\mJ_{\theta}(\vy) - \mJ_{\theta}(\tilde{\vy}))^{\top} (f_{\theta}(\tilde{\vy}) - \vx )\|_{2} \\
\overset{\text{(a)}}{\leq{}} & M_{J} L_{f} \cdot \|\vy - \tilde{\vy}\|_{2} + L_{J} B \cdot \|\vy - \tilde{\vy}\|_{2} 
={} (M_{J} L_{f} + L_{J}  B) \cdot \|\vy - \tilde{\vy}\|_{2},
\end{align*}
where inequality (a) comes from~\cref{assump:basic_assumptions}. Thus, $\Phi_{\theta}(\vx,\cdot)$ is $L_{\Phi}$-Lipschitz continuous with $L_{\Phi} = M_{J}L_{f} + L_{J}B$. On the other hand,
\begin{align*}
\vg_{\mathrm{c}}^{\theta} = 2 \, \E_{p_{\mathrm{c}}(\rvx, \rvy)} \Phi_{\theta}(\rvx, \rvy), \quad
\vg_{\mathrm{real}}^{\theta} = 2 \, \E_{q_{X,Y}(\rvx, \rvy)} \Phi_{\theta}(\rvx, \rvy),
\end{align*}
thus
\begin{align*}
\|\vg_{\mathrm{c}}^{\theta} - \vg_{\mathrm{real}}^{\theta}\|_{2}
\leq{} & 2 \, \E_{q_{X}(\rvx)} \|\E_{p_{\mathrm{c2n}}(\rvy \mid \rvx)} \Phi_{\theta}(\rvx, \rvy) - \E_{q_{Y\mid X}(\rvy \mid \rvx)} \Phi_{\theta}(\rvx, \rvy)\|_{2} \\
\overset{\text{(b)}}{\leq{}} & 2 L_{\Phi} \cdot \E_{q_{X}(\rvx)} \gW_{1}\big(p_{\mathrm{c2n}}(\cdot \mid \rvx), q_{Y\mid X}(\cdot \mid \rvx) \big) \\
\overset{\text{(c)}}{\leq{}} & 2 L_{\Phi} \cdot \E_{q_{X}(\rvx)} \gW_{2}\big(p_{\mathrm{c2n}}(\cdot \mid \rvx), q_{Y\mid X}(\cdot \mid \rvx) \big),
\end{align*}
where inequality~$\mathrm{(b)}$ follows from the Kantorovich--Rubinstein duality, and inequality~$\mathrm{(c)}$ follows from the Cauchy--Schwarz inequality.
\end{proof}

\begin{lemma}
\label{lemma:masked_square}
For any $\va \in \sR^{n}$, the following identity holds
\begin{align*}
& {\textstyle \E_{\rho_{r}(\rvm)} \|\rvm \odot \va\|_{2}^{2} = (1-r) \cdot \|\va\|_{2}^{2}.}
\end{align*}
\end{lemma}

\begin{proof}[Proof of~\cref{lemma:masked_square}]
Expanding the squared $\ell_2$ norm elementwise gives
\begin{equation*}
{\textstyle 
\E_{\rho_{r}(\rvm)} \|\rvm \odot \va\|_{2}^{2} 
= \sum_{i} \E_{\rho_{r}(\rvm)} | m_{i} a_{i}|^{2}
= \sum_{i} \big( |a_{i}|^{2} \cdot \E_{\rho_{r}(\rvm)} [m_{i}^2] \big).
}
\end{equation*}
Since $m_{i} \sim \mathrm{Bernoulli}(1-r)$, we have $\E_{\rho_{r}(\rvm)} [m_{i}^{2}] = 1-r$. Therefore,
\begin{equation*}
{\textstyle \E_{\rho_{r}(\rvm)} \|\rvm \odot \va\|_{2}^{2}
= (1-r) \cdot \sum_{i}|a_i|^2
= (1-r) \cdot \|\va\|_{2}^{2},}
\end{equation*}
which completes the proof.
\end{proof}

\begin{proof}[Proof of~\cref{prop:clean_grad_bias}(ii)]
Given $\rvx \sim q_{X}$, let $\mu = p_{\mathrm{c2n}}(\cdot \mid \rvx)$ and $\nu = q_{Y\mid X}(\cdot \mid \rvx)$, and $\mu^{(r)}$ and $\nu^{(r)}$ denote the distributions of $\hat{\rvy}^{(r)} = \rvm \odot \hat{\rvy}$ and $\rvy^{(r)} = \rvm \odot \rvy$, respectively, where
$\hat{\rvy}\sim\mu$, $\rvy\sim\nu$, and $\rvm\sim\rho_r$. For any coupling $\pi\in\Pi(\mu,\nu)$, define the induced coupling
$\pi^{(r)}\in\Pi(\mu^{(r)},\nu^{(r)})$ by
\begin{equation*}
\pi^{(r)} (\hat{\rvy}^{(r)}, \rvy^{(r)}) = \iint \delta(\hat{\rvy}^{(r)} - \rvm \odot \hat{\rvy} ) \; \delta (\rvy^{(r)} - \rvm \odot \rvy ) \, \df \pi(\hat{\rvy}, \rvy) \, \rho_{r}(\df \rvm).
\end{equation*}
By the definition of the 2-Wasserstein distance,
\begin{align*}
\gW_{2}^{2}\big(\mu^{(r)}, \nu^{(r)} \big) \leq{} &
\E_{\pi^{(r)}(\hat{\rvy}^{(r)}, \rvy^{(r)})} \|\hat{\rvy}^{(r)} - \rvy^{(r)}\|_{2}^{2} 
={} \E_{\pi(\hat{\rvy}, \rvy) \rho_{r}(\rvm)} \|\rvm \odot (\hat{\rvy} - \rvy)\|_{2}^{2} \\ 
\overset{\text{(a)}}{={}} & (1-r) \cdot \E_{\pi(\hat{\rvy}, \rvy)} \|\hat{\rvy} - \rvy\|_{2}^{2},
\end{align*}
where equality (a) follows from~\cref{lemma:masked_square}. Taking the infimum over $\pi \in \Pi(\mu, \nu)$ yields~\eqref{eq:mask_dist_effect}.
\end{proof}

\subsection{Proof of Proposition~\ref{prop:noisy_grad_bias}}
\label{appendix:proof_prop_noisy_grad_bias}

\begin{proof}[Proof of~\cref{prop:noisy_grad_bias}(i)]
We first express the gradient bias as
\begin{align*}
\|\vg_{\mathrm{n}}^{\theta} - \vg_{\mathrm{real}}^{\theta}\|_{2}
={} & 2 \, \|\nabla_{\theta} \E_{(\rvx, \rvy), \rvn_{\text{g}}} \langle f_{\theta}(\rvy) - \rvx, \rvn_{\text{g}} \rangle\|_{2} 
={} 2 \, \|\nabla_{\theta} \E_{\rvx, \rvn, \rvn_{\text{g}}} \langle f_{\theta}(\rvx + \rvn) - \rvx, \rvn_{\text{g}} \rangle\|_{2}.
\end{align*}
According to Taylor's expansion, we have
\begin{equation*}
f_{\theta}(\rvx + \rvn) = f_{\theta}(\rvx) + \mJ_{f_{\theta}}(\rvx) \rvn + \gR
\end{equation*}
where the $i$-th component of the higher-order residual $\gR$ is
\begin{equation*}
\gR_{i} = \int_{0}^{1} (1-t) \, \rvn^{\top} \big[ \nabla_{\rvx}^{2} f_{\theta,i}(\rvx + t \rvn)\big] \rvn \, \df t.
\end{equation*}
Substituting this expansion into the gradient expression gives
\begin{align*}
& \nabla_{\theta} \E_{\rvx, \rvn, \rvn_{\mathrm{g}}} \langle f_{\theta}(\rvx + \rvn) - \rvx, \rvn_{\mathrm{g}} \rangle \\
={} & \E_{\rvx, \rvn, \rvn_{\mathrm{g}}} \big[ \nabla_{\theta}\langle f_{\theta}(\rvx), \rvn_{\mathrm{g}} \rangle 
+ \nabla_{\theta} \langle \mJ_{f_{\theta}}(\rvx) \rvn, \rvn_{\mathrm{g}} \rangle 
+ \nabla_{\theta} \langle \gR, \rvn_{\mathrm{g}} \rangle \big] \\
={}  & T_{\mathrm{zero}} + T_{\mathrm{first}} + T_{\mathrm{high}}.
\end{align*}

\textbf{(i) Zero-order term.} By the zero-mean assumption $\E[\rvn_{\mathrm{g}} \mid \rvx]=\mathbf{0}$,
\begin{equation*}
T_{\mathrm{zero}} = \E_{\rvx} \langle \mJ_{\theta}(\rvx), \E[\rvn_{\mathrm{g}} \mid \rvx] \rangle = \mathbf{0}.
\end{equation*}

\textbf{(ii) First order term.} 
Since
\begin{align*}
T_{\mathrm{first}}
={} & \nabla_{\theta} \E_{\rvx, \rvn, \rvn_{\mathrm{g}}} [\Tr (\mJ_{f_{\theta}}(\rvx) \rvn\rvn_{\mathrm{g}}^{\top} ) ]
={} \nabla_{\theta} \E_{\rvx} [\Tr (\mJ_{f_{\theta}}(\rvx) \Cov (\rvn, \rvn_{\mathrm{g}} \mid \rvx) ) ].
\end{align*}
By the regularity assumption on $\mJ_{f_{\theta}}$, it follows that
\begin{equation*}
\|T_{\mathrm{first}}\|_{2} \leq M \cdot \E_{q_{X}(\rvx)} \|\Cov (\rvn, \rvn_{\mathrm{g}} \mid \rvx)\|_{2}.
\end{equation*}

\textbf{(iii) Higher-order term.} The residual contribution is
\begin{equation*}
T_{\mathrm{high}} 
={} \int_{0}^{1} (1-t) \cdot \E_{\rvx, \rvn, \rvn_{\mathrm{g}}} \Big[\nabla_{\theta}  \sum_{i} (\rvn_{\mathrm{g}})_{i} \cdot \rvn^{\top} [\nabla_{\rvx}^{2} f_{\theta,i}(\rvx + t\rvn)] \rvn \Big] \, \df t.
\end{equation*}
By the assumed bound on the Hessian-related term and the moment assumptions on $\rvn$ and $\rvn_{\mathrm{g}}$, we have
\begin{equation*}
\|T_{\mathrm{high}}\|_{2} 
\leq{} \tfrac{M}{2} \cdot \E_{\rvx, \rvn, \rvn_{\mathrm{g}}} \big[\|\rvn_{\mathrm{g}}\|_{2} \|\rvn\|_{2}^{2} \big] 
\leq{} \tfrac{M}{2} \cdot \sqrt{\E\|\rvn_{\mathrm{g}}\|_{2}^{2} \cdot \E\|\rvn\|_{2}^{4}}.
\end{equation*}
Combining the above bounds yields the bound in~\eqref{eq:n2n_grad_error}.
\end{proof}

\begin{proof}[Proof of~\cref{prop:noisy_grad_bias}(ii)]
It suffices to prove the identity elementwise. For any pair of indices $(i,j)$, we show that
\begin{equation*}
\big[\Cov(\rvn^{(r)}, \rvn_{\mathrm{g}} \mid \rvx )\big]_{i,j} = (1-r) \cdot [\Cov( \rvn, \rvn_{\mathrm{g}} \mid\rvx )]_{i,j}
\end{equation*}
Without loss of generality, we assume all random variables are one-dimensional scalars.
By the zero-mean assumption $\E[\rvn_{\mathrm{g}} \mid \rvx] = \mathbf{0}$, we have
\begin{equation*}
\Cov ( \rvn^{(r)}, \rvn_{\mathrm{g}} \mid \rvx )
={} \E [\rvn^{(r)} \rvn_{\mathrm{g}} \mid \rvx ] - \E [\rvn^{(r)} \mid \rvx] \cdot \E [\rvn_{\mathrm{g}} \mid \rvx ] 
={} \E [\rvn^{(r)} \rvn_{\mathrm{g}} \mid \rvx ].
\end{equation*}
By definition, the masked noise satisfies
\begin{equation*}
\rvn^{(r)} 
={} \rvm \cdot \rvy - \rvx 
={} \rvm \cdot \rvn - (\mathbf{1} - \rvm) \cdot \rvx,
\end{equation*}
where $\rvm \sim \rho_r$ is independent of $\rvn$ and $\rvn_{\mathrm{g}}$. Therefore,
\begin{align*}
\Cov(\rvn^{(r)}, \rvn_{\mathrm{g}} \mid \rvx) 
={} & \E [\rvm \cdot (\rvn \rvn_{\mathrm{g}}) \mid \rvx ] - \E [(\mathbf{1} - \rvm) \cdot (\rvx \rvn_{\mathrm{g}}) \mid \rvx ] \\
={} & (1-r) \cdot \E [\rvn \rvn_{\mathrm{g}} \mid \rvx ] - r \cdot \rvx \cdot \E[\rvn_{\mathrm{g}} \mid \rvx] \\
={} & (1-r) \cdot \Cov(\rvn, \rvn_{\mathrm{g}} \mid \rvx),
\end{align*}
which completes the proof.
\end{proof}

\subsection{Proof of Theorem~\ref{thm:masked_generalization_error_c}}
\label{appendix:proof_masked_generalization_error_c}

\begin{proof}[Proof of~\cref{thm:masked_generalization_error_c}]
For any mask ratio $r\in[0,1]$, let
\begin{equation}
\label{eq:grad_masked_n2c}
\vg_{\mathrm{m-real}}^{\theta}(r) = \nabla_{\theta} \E_{q_{X,Y}(\rvx, \rvy) \rho_{r}(\rvm)} \|f_{\theta}(\rvm \odot \rvy) - \rvx\|_{2}^{2}
\end{equation}
denote the gradient of the masked supervised objective. By the triangle inequality,
\begin{align*}
\|\vg_{\mathrm{m-c}}^{\theta}(r) - \vg_{\mathrm{real}}^{\theta}\|_{2} 
\leq{} & \|\vg_{\mathrm{m-c}}^{\theta}(r) - \vg_{\mathrm{m-real}}^{\theta}(r)\|_{2}
+ \|\vg_{\mathrm{m-real}}^{\theta}(r) - \vg_{\mathrm{real}}^{\theta}\|_{2} \\
={} & \gE_{\mathrm{dist}}(r) + \gE_{\mathrm{info}} (r).
\end{align*}

\textbf{Distribution bias $\gE_{\mathrm{dist}}(r)$.} Recall that $\Phi_{\theta}(\vx, \vy) = \mJ_{\theta}(\vy)^{\top}(f_{\theta}(\vy) - \vx)$ defined in~\cref{appendix:proof_prop_clean_grad_bias} is $L_{\Phi}$-Lipschitz continuous with respect to $\vy$, we have
\begin{align*}
\gE_{\mathrm{dist}}(r)
\leq{} & 2 \,\E_{q_{X}(\rvx)}\|\E_{p_{\mathrm{c2n}}^{(r)}(\hat{\rvy}^{(r)} \mid \rvx)} \Phi_{\theta}(\rvx, \hat{\rvy}^{(r)}) - \E_{q_{Y\mid X}^{(r)}(\rvy^{(r)} \mid \rvx)} \Phi_{\theta}(\rvx, \rvy^{(r)})\|_{2} \\
\leq{} & 2L_{\Phi} \cdot \E_{q_{X}(\rvx)} \gW_{2} \big(p_{\mathrm{c2n}}^{(r)}(\cdot \mid \rvx),  q_{Y\mid X}^{(r)}(\cdot \mid \rvx)\big) \\
\overset{\text{(a)}}{\leq{}} & 2 L_{\Phi} \cdot \sqrt{1-r} \cdot \E_{q_{X}(\rvx)} \gW_{2} \big(p_{\mathrm{c2n}}(\cdot \mid \rvx),  q_{Y\mid X}(\cdot \mid \rvx)\big),
\end{align*}
where inequality (a) follows from~\cref{prop:clean_grad_bias}(ii).

\textbf{Information bias $\gE_{\mathrm{info}}(r)$.} 
The Lipschitz continuity of $\Phi_{\theta}(\vx,\cdot)$ gives
\begin{align*}
\gE_{\mathrm{info}}(r) 
\leq{} & 2 \, \E_{q_{X,Y}(\rvx, \rvy) \rho_{r}(\rvm)} \|\Phi_{\theta}(\rvx, \rvy) - \Phi_{\theta}(\rvx, \rvm \odot\rvy)\|_{2} \\
\leq{} & 2L_{\Phi} \cdot \E_{q_{Y}(\rvy) \rho_{r}(\rvm)} \|(\mathbf{1} - \rvm) \odot \rvy\|_{2} 
\overset{\text{(b)}}{\leq{}} 2 L_{\Phi} \cdot \sqrt{r \cdot \E_{q_{Y}(\rvy)} \|\rvy\|_{2}^{2}},
\end{align*}
where inequality (b) follows from the Cauchy-Schwarz inequality and~\cref{lemma:masked_square}.
Combining the two bounds yields~\eqref{eq:masked_generalization_bound}.
\end{proof}

\subsection{Proof of Theorem~\ref{thm:masked_generalization_error_n}}
\label{appendix:proof_masked_generalization_error_n}

\begin{lemma}
\label{lemma:gamma_estimation}
Given $\mA \in \sR^{n\times n}$, let $\sigma_{1} = \cdots = \sigma_{k} > \sigma_{k+1} \geq \cdots \geq \sigma_{n}$ denote its singular values. For any $r\in[0,1]$, we have
\begin{equation}
\label{eq:gamma_estimation_lemma0}
\E_{\rho_{r}(\rvm)} \|\mathrm{diag}(\rvm) \, \mA\|_{2}
\leq{} \sqrt{(1-r^{k}) \cdot \big(\sigma_{1}^{2} - \sigma_{k+1}^{2}\big) + (1-r^{n}) \cdot \sigma_{k+1}^{2}},
\end{equation}
where we adopt the convention $\sigma_{n+1} = 0$.
\end{lemma}

\begin{proof}[Proof of~\cref{lemma:gamma_estimation}]
The bound holds trivially for $k=n$, so we only consider the case $k<n$. For any $\rvm \sim \rho_{r}$, let $\mD_{\rvm} = \mathrm{diag}(\rvm)$. Consider the eigen-decomposition $\mA\mA^{\top} = \sum_{i=1}^{n}\sigma_{i}^{2}\vu_{i}\vu_{i}^{\top}$, and define $\mU = \big(\vu_{1}, \ldots, \vu_{k} \big) \in \sR^{n\times k}$. We have
\begin{equation*}
\textstyle
\mA\mA^{\top}
\preceq{} (\sigma_{1}^{2} - \sigma_{k+1}^{2}) \mU\mU^{\top} + \sigma_{k+1}^{2} \mI.
\end{equation*}
It follows that $\mD_{\rvm}\mA \mA^{\top} \mD_{\rvm} \preceq{} (\sigma_{1}^{2} - \sigma_{k+1}^{2}) \mD_{\rvm}\mU\mU^{\top} \mD_{\rvm} + \sigma_{k+1}^{2}\mD_{\rvm}$. Consequently,
\begin{align*}
\|\mD_{\rvm}\mA\|_{2}^{2} 
\leq{} & (\sigma_{1}^{2} - \sigma_{k+1}^{2}) \cdot \|\mD_{\rvm}\mU\mU^{\top} \mD_{\rvm}\|_{2} + \sigma_{k+1}^{2} \cdot \|\mD_{\rvm}\|_{2} \\
={} & (\sigma_{1}^{2} - \sigma_{k+1}^{2}) \cdot \|\mU^{\top} \mD_{\rvm} \mU\|_{2} + \sigma_{k+1}^{2} \cdot \sI(\rvm \neq 0).
\end{align*}
Since the eigenvalues of $\mU^{\top} \mD_{\rvm} \mU$ lie in $[0,1]$, the Cauchy--Binet formula gives 
\begin{align*}
\E_{\rho_{r}(\rvm)}\|\mU^{\top} \mD_{\rvm} \mU\|_{2}
\leq{} & 1 - \E_{\rho_{r}(\rvm)} \big[\det (\mI - \mU^{\top} \mD_{\rvm} \mU) \big] 
={} 1 - r^{k},
\end{align*}
which establishes~\eqref{eq:gamma_estimation_lemma0} according to Cauchy-Schwarz inequality.
\end{proof}

\begin{proof}[Proof of~\cref{thm:masked_generalization_error_n}]
Recall that $\Phi_{\theta}(\vx, \vy) = \mJ_{\theta}(\vy)^{\top}(f_{\theta}(\vy) - \vx)$. Given $\rvx\sim q_{X}$, let $\rvn$ and $\rvn_{\mathrm{g}}$ denote the noise components of $\rvy \sim q_{Y\mid X}(\cdot \mid \rvx)$ and $\rvy_{\mathrm{g}} \sim  p_{\mathrm{n2n}}(\cdot \mid \rvy)$, respectively. Since
\begin{align*}
\vg_{\mathrm{m-n}}^{\theta}(r) 
={} & 2 \, \big( \E \langle \mJ_{\theta}(\rvy^{(r)}), f_{\theta}(\rvy^{(r)}) - \rvx\rangle 
- \E \langle \mJ_{\theta}(\rvy^{(r)}), \rvn_{\mathrm{g}} \rangle \big), \\
\vg_{\mathrm{real}}^{\theta} ={} & 2 \, \E  \langle \mJ_{\theta}(\rvy), f_{\theta}(\rvy) - \rvx\rangle,
\end{align*}
the gradient bias can be bounded as
\begin{align*}
\|\vg_{\mathrm{m-n}}^{\theta}(r) - \vg_{\mathrm{real}}^{\theta}\|_{2} 
\leq{} & 2 \, \big( \|\E[ \Phi_{\theta}(\rvx, \rvy^{(r)}) - \Phi_{\theta}(\rvx,\rvy) ] \|_{2}
+ \| \E \langle \mJ_{\theta}(\rvy^{(r)}), \rvn_{\mathrm{g}} \rangle\|_{2} \big) \\
={} & 2 \, (\gE_{\mathrm{info}}(r) + \gE_{\mathrm{cov}}(r) ).
\end{align*}

\textbf{Information-loss bias $\gE_{\mathrm{info}}(r)$.}
With the results in~\cref{lemma:masked_square}, we have
\begin{equation*}
\gE_{\mathrm{info}}(r)
\leq{} L_{\Phi} \cdot \E_{\rvm, \rvy} \|(\mathbf{1} - \rvm) \odot \rvy\|_{2}
\leq{} L_{\Phi} \cdot \sqrt{r \cdot \E_{q_{Y}(\rvy)} \|\rvy\|_{2}^{2}}.
\end{equation*}

\textbf{Residual covariance bias $\gE_{\mathrm{cov}}(r)$.} 
Let $\rvx^{(r)} = \rvm \odot \rvx$ and $\rvn^{(r)} = \rvm \odot \rvn$, where $\rvm \sim \rho_{r}$. Taylor's expansion gives
\begin{equation*}
f_{\theta}(\rvy^{(r)})
={} f_{\theta}(\rvx^{(r)} + \rvn^{(r)})
= f_{\theta}(\rvx^{(r)}) 
+ \mJ_{f_{\theta}}(\rvx^{(r)}) \rvn^{(r)} 
+ \gR,
\end{equation*}
where the $i$-th component of the residual $\gR$ is
\begin{equation*}
\gR_{i} = \int_{0}^{1} (1-t) \cdot (\rvn^{(r)})^{\top} [\nabla_{\rvx}^{2} f_{\theta, i}(\rvx^{(r)} + t \rvn^{(r)}) ] \rvn^{(r)} \, \df t.
\end{equation*}
Therefore,
\begin{align*}
\gE_{\mathrm{cov}}(r) 
\leq{} & \|\nabla_{\theta} \E \langle f_{\theta}(\rvx^{(r)}), \rvn_{\mathrm{g}} \rangle \|_{2} 
+ \|\nabla_{\theta} \E \langle \mJ_{f_{\theta}}(\rvx^{(r)}) \rvn^{(r)}, \rvn_{\mathrm{g}} \rangle \|_{2}
+ \|\nabla_{\theta} \E \langle \gR, \rvn_{\mathrm{g}} \rangle  \|_{2} \\
={} & \|T_{\mathrm{zero}}\|_{2} + \|T_{\mathrm{first}}\|_{2} + \|T_{\mathrm{high}}\|_{2}.
\end{align*}

\textbf{(i)} For the zero-order term, by $\E[\rvn_{\mathrm{g}} \mid \rvx]=\mathbf{0}$ and the independence of $\rvm$ from $(\rvx,\rvn_{\mathrm{g}})$,
\begin{equation*}
T_{\mathrm{zero}}
= \E_{\rvx^{(r)}} \langle \mJ_{\theta}(\rvx^{(r)}), \E[\rvn_{\mathrm{g}} \mid \rvx^{(r)}]\rangle
={} \E_{\rvx, \rvm} \langle \mJ_{\theta}(\rvm \odot\rvx), \E[\rvn_{\mathrm{g}} \mid \rvx]\rangle
= 0.
\end{equation*}

\textbf{(ii)} For the first-order term, we have
\begin{align*}
\E_{\rvx^{(r)}, \rvn^{(r)}, \rvn_{\mathrm{g}}} \langle \mJ_{f_{\theta}}(\rvx^{(r)}) \rvn^{(r)}, \rvn_{\mathrm{g}} \rangle
={} \E_{\rvx, \rvm} \big[\Tr\big(\mJ_{f_{\theta}}(\rvm \odot \rvx) \, \mathrm{diag}(\rvm) \, \E[\rvn \rvn_{\mathrm{g}}^{\top} \mid \rvx] \big) \big].
\end{align*}
By the regularity assumption on $\mJ_{f_{\theta}}$, we obtain
\begin{align*}
\|T_{\mathrm{first}}\|_{2}
\leq{} & \E_{\rvx, \rvm} \big\|\nabla_{\theta} \Tr\big(\mJ_{f_{\theta}}(\rvm \odot \rvx) \, \mathrm{diag}(\rvm) \, \E[\rvn \rvn_{\mathrm{g}}^{\top} \mid \rvx] \big) \big\|_{2} \\
\leq{} & M \cdot \E_{\rvx, \rvm} \big\|\mathrm{diag}(\rvm) \, \E[\rvn \rvn_{\mathrm{g}}^{\top} \mid \rvx] \big\|_{2}
={} M \cdot \E_{\rvx, \rvm} \big\|\mathrm{diag}(\rvm) \, \Cov(\rvn, \rvn_{\mathrm{g}} \mid \rvx) \big\|_{2}.
\end{align*}

\textbf{(iii)} For the higher-order term, the assumed Hessian-related bound gives
\begin{align*}
\|T_{\mathrm{high}}\|_{2}
\leq{} & \tfrac{M}{2} \cdot \E_{\rvn^{(r)},\rvn_{\mathrm{g}}} [\|\rvn_{\mathrm{g}}\|_{2} \cdot \|\rvn^{(r)}\|_{2}^{2} ]
={} \tfrac{M}{2} \cdot \E_{\rvn, \rvn_{\mathrm{g}}} \big[\|\rvn_{\mathrm{g}}\|_{2} \cdot \E[\|\rvm \odot \rvn\|_{2}^{2} \mid \rvn] \big] \\
\overset{\text{(a)}}{={}} & \tfrac{M(1-r)}{2} \cdot \E[\|\rvn_{\mathrm{g}}\|_{2} \cdot \|\rvn\|_{2}^{2}]
\leq{} \tfrac{M(1-r)}{2} \cdot \sqrt{\E\|\rvn_{\mathrm{g}}\|_{2}^{2} \cdot \E\|\rvn\|_{2}^{4}},
\end{align*}
where equality (a) follows from~\cref{lemma:masked_square}. Combining the bounds for $\gE_{\text{info}}(r)$ and $\gE_{\text{cov}}(r)$ gives~\eqref{eq:m-n2n_grad_error}. Furthermore, \eqref{eq:gamma_bound} follows by applying~\eqref{eq:gamma_estimation_lemma0} with $\mA = \Cov(\rvn, \rvn_{\mathrm{g}} \mid \rvx)$ for $\rvx \sim q_{X}$.
\end{proof}

\subsection{Proof of Remark~\ref{remark:grad_bias_masked_n2p}}
\label{appendix:proof_grad_bias_masked_n2p}

\begin{proof}[Proof of~\cref{remark:grad_bias_masked_n2p}]
Recall $\vg_{\mathrm{m-real}}^{\theta}(r)$ defined in~\eqref{eq:grad_masked_n2c} denotes the gradient of the masked supervised objective. We have
\begin{align*}
\|\overline{\vg}_{\mathrm{m-n}}^{\theta}(r) - \vg_{\mathrm{real}}^{\theta}\|_{2} 
\leq{} & \|\vg_{\mathrm{m-real}}^{\theta}(r) - \vg_{\mathrm{real}}^{\theta}\|_{2} + \|\overline{\vg}_{\mathrm{m-n}}^{\theta}(r) - \vg_{\mathrm{m-real}}^{\theta}(r)\|_{2} \\
={} & \gE_{\mathrm{info}}(r) + \gE_{\mathrm{dist}}(r).
\end{align*}

\textbf{Information bias $\gE_{\mathrm{info}}(r)$.} 
Recall that $\Phi_{\theta}(\vx,\vy) = \mJ_{\theta}(\vy)^{\top}(f_{\theta}(\vy)-\vx)$ defined in~\cref{appendix:proof_prop_clean_grad_bias} and its $L_{\Phi}$-Lipschitz continuity with respect to $\vy$, we have
\begin{align*}
\gE_{\mathrm{info}}(r) 
={} & 2 \, \|\E_{q_{X,Y}(\rvx, \rvy) \rho_{r}(\rvm)} [\Phi_{\theta}(\rvx, \rvy) - \Phi_{\theta}(\rvx, \rvm \odot \rvy) ] \|_{2} \\
\leq{} & {\textstyle 2 L_{\Phi} \cdot \E_{q_{Y}(\rvy) \rho_{r}(\rvm)} \|(\mathbf{1} - \rvm) \odot \rvy\|_{2} 
\leq{} 2 L_{\Phi} \cdot \sqrt{r \cdot \E_{q_{Y}(\rvy)} \|\rvy\|_{2}^{2}}}.
\end{align*}

\textbf{Distribution bias $\gE_{\mathrm{dist}}(r)$.} Given $\rvy \sim q_{Y}$, we have
\begin{equation*}
\E_{\rho_{r}(\rvm)} \|\mJ_{\theta}(\rvm \odot \rvy)\|_{2}
\leq{} \|\mJ_{\theta}(\mathbf{0})\|_{2} + L_{J} \cdot \E_{\rho_{r}(\rvm)} \|\rvm \odot \rvy\|_{2}
\leq{} M_{J} + L_{J} \cdot \sqrt{1-r} \cdot \|\rvy\|_{2}. 
\end{equation*}
Following Kantorovich-Rubinstein duality and Jensen's inequality, we have
\begin{equation*}
\| \E_{p_{\phi}(\rvx \mid \rvy)}[\rvx] - \E_{q_{X\mid Y}(\rvx \mid \rvy)}[\rvx] \|_{2} 
\leq{} \gW_{2}\big(p_{\phi}(\cdot \mid \rvy), q_{X\mid Y}(\cdot \mid \rvy) \big).
\end{equation*}
Consequently,
\begin{align*}
\gE_{\mathrm{dist}}(r) 
={} & 2 \, \|\E_{q_{Y}(\rvy) \rho_{r}(\rvm)} [\mJ_{\theta}(\rvm \odot \rvy)^{\top} (\E_{p_{\phi}(\rvx \mid \rvy)}[\rvx] - \E_{q_{X\mid Y}(\rvx \mid \rvy)}[\rvx] ) ]\|_{2} \\
\leq{} & 2 \, \E_{q_{Y}(\rvy)} [\|\E_{\rho_{r}(\rvm)} \mJ_{\theta}(\rvm \odot \rvy)\|_{2} \cdot\| \E_{p_{\phi}(\rvx \mid \rvy)}[\rvx] - \E_{q_{X\mid Y}(\rvx \mid \rvy)}[\rvx] \|_{2} ] \\
\leq{} & 2 M_{J} \cdot \E_{q_{Y}(\rvy)} \gW_{2}\big(p_{\phi}(\cdot \mid \rvy), q_{X\mid Y}(\cdot \mid \rvy) \big) \\
& + 2L_{J} \cdot \sqrt{1-r} \cdot \E_{q_{Y}(\rvy)} \big[\|\rvy\|_{2} \cdot \gW_{2}\big(p_{\phi}(\cdot | \rvy), q_{X\mid Y}(\cdot \mid \rvy) \big) \big].
\end{align*}
With $\E_{q_{Y}(\rvy)} \big[\|\rvy\|_{2} \cdot \gW_{2}\big(p_{\phi}(\cdot \mid \rvy), q_{X\mid Y}(\cdot \mid \rvy) \big) \big]$ bounded by
\begin{equation*}
\sqrt{\E_{q_{Y}(\rvy)}\|\rvy\|_{2}^{2}} \cdot \sqrt{\E_{q_{Y}(\rvy)} \gW_{2}^{2} \big(p_{\phi}(\cdot \mid \rvy), q_{X\mid Y}(\cdot \mid \rvy) \big)},
\end{equation*}
we show that
\begin{equation*}
\gE_{\mathrm{dist}}(r) 
\lesssim{} \sqrt{(1-r) \cdot \E_{q_{Y}(\rvy)}\gW_{2}^{2} \big(p_{\phi}(\cdot \mid \rvy), q_{X\mid Y}(\cdot \mid \rvy) \big)}.
\end{equation*}
Combining the two bounds yields~\eqref{eq:grad_bias_masked_n2p}.
\end{proof}

\bibliographystyle{siamplain}
\bibliography{references}
\end{document}